\documentclass[lettersize,journal]{IEEEtran}
\usepackage[T1]{fontenc}
\usepackage{cite}
\usepackage{amsmath,amssymb,amsfonts}
\usepackage{array}
\usepackage{graphicx}
\usepackage{url}
\usepackage{textcomp}
\usepackage{stfloats}
\usepackage{placeins}
\usepackage{needspace}
\usepackage{algorithmic}
\usepackage[hidelinks]{hyperref}
\usepackage{orcidlink}
\newcounter{algorithm}
\AtBeginDocument{\bstctlcite{IEEE:BSTcontrol}}

\def\BibTeX{{\rm B\kern-.05em{\sc i\kern-.025em b}\kern-.08em
    T\kern-.1667em\lower.7ex\hbox{E}\kern-.125emX}}

\begin{document}
\title{Text2EMG: Text-Conditioned Multichannel sEMG Generation\\via Flow Matching}
\author{\resizebox{0.96\textwidth}{!}{Chiyue Wang\,\orcidlink{0009-0005-3825-9944},
Xiuheng Wang\,\orcidlink{0000-0002-0115-5034},
Yang Gao\,\orcidlink{0000-0001-6811-0183}, and
Zhanpeng Jin\,\orcidlink{0000-0002-3020-3736}, \IEEEmembership{Senior Member, IEEE}}%
\thanks{
The authors are with the School of Future Technology, South China University of Technology, Guangzhou 511442, China (e-mail: 202420163875@mail.scut.edu.cn; xiuhengwang@scut.edu.cn; gaoyang2025@scut.edu.cn; zjin@scut.edu.cn).}}

\maketitle
\thispagestyle{plain}

\begin{abstract}
Surface electromyography (sEMG) records muscle activity and supports motor intent recognition and human-computer interaction. Multimodal large language models align representations of images, speech, and other modalities with language. This paradigm is beginning to extend to sEMG signals. To learn how to interpret hand actions from sEMG, these models need many examples that pair waveforms with action descriptions. Widely used sEMG datasets mostly provide action labels and rarely describe how the hand moves. To construct such pairs, we propose Text2EMG, a framework for generating multichannel sEMG from text. Text2EMG tokenizes each action description and uses the semantically adapted token sequence to condition hierarchical flow matching. Hand pose measurements provide motor-consistency supervision during training. Configuration-aware Ring adaptation uses the generated source waveforms to synthesize signals at unobserved target electrodes. On EMG2POSE and NinaPro-DB2, Text2EMG achieves the lowest Physio-FID and motion MAE among the compared methods. In the text ablations, the full model responds most accurately to action switches and paraphrases. Pose guidance improves the accuracy of motion decoded from generated sEMG. Ring adaptation gives the lowest adjacent-channel correlation error in every tested layout.

\end{abstract}

\par\medskip
\noindent\includegraphics[width=\columnwidth]{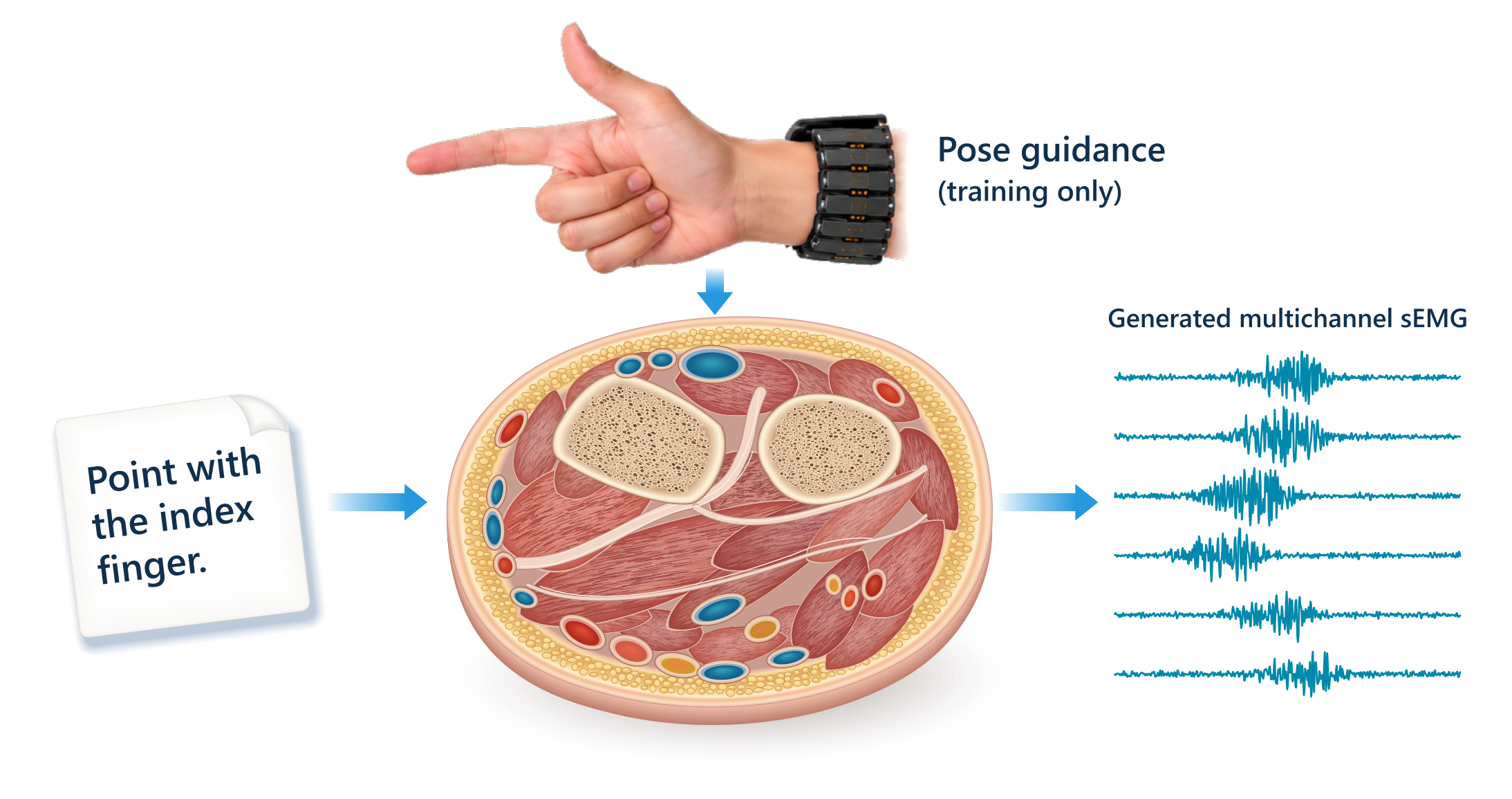}\par

\Needspace{5\baselineskip}
\section{Introduction}
\label{sec:introduction}

\IEEEPARstart{S}{urface} electromyography (sEMG) records muscle activity and provides a source of motor information for human-computer interaction~\cite{kaifosh2025neuromotor} and robotic prosthetic control~\cite{atzori2014ninapro}. Multimodal large language models align representations of images, speech, and other modalities with language~\cite{xu2025qwenomni}. Recent work has begun to apply language models to sEMG activity recognition and upper-limb motion estimation~\cite{wang2026llmsemg,liu2026emgmotionlm}. To learn how to interpret hand actions from sEMG, a language model needs many examples that pair waveforms with descriptions of the corresponding actions. Common sEMG datasets provide action labels and hand pose measurements but rarely include natural-language descriptions~\cite{salter2024emg2pose,atzori2014ninapro}. Generating multichannel waveforms from action descriptions offers a way to build such pairs. Because electrode placement affects how the same action is recorded, the generated waveforms must reflect the action and the channel relationships at the specified electrode sites.

Text-conditioned generation is widely used for image, video, and speech synthesis~\cite{rombach2022latentdiffusion,ho2022videodiffusion,ren2021fastspeech2}. It has also extended to time series, allowing natural-language descriptions to specify temporal patterns across domains~\cite{gu2025verbalts,ge2025t2s,li2025bridge}. In physiological signal generation, Text-to-ECG and DiffuSETS use clinical reports to synthesize multilead ECG~\cite{chung2023texttoecg,lai2025diffusets}, while Concept2Brain synthesizes EEG responses from text semantics~\cite{santosmayo2026concept2brain}. EMG generation has progressed from generative adversarial networks~\cite{coelho2023wgangp} to diffusion models such as PatchEMG and flow-matching models such as EMGFlow~\cite{xiong2024patchemg,jiang2026emgflow}. These EMG generators take action categories or other nontext conditions as inputs. Here, the input is a natural-language description of the hand action to be synthesized.

Synthesizing EMG from action descriptions raises three research questions.

\noindent\textbf{RQ1: How can text control EMG generation?} Text describes how the hand moves, leaving the timing and amplitude of activation in individual channels implicit. The generator must infer coordinated muscle activity from discrete action semantics and translate it into continuous multichannel EMG waveforms.

\noindent\textbf{RQ2: How can generated EMG be physiologically and physically plausible?} Generated EMG should reproduce the signal characteristics of measured EMG and encode the intended movement. Paired hand pose measurements provide a reference for motion decoded from EMG~\cite{salter2024emg2pose,cui2026embridge}.

\noindent\textbf{RQ3: How can generation adapt to different electrode configurations and synthesize signals at unobserved target electrodes?} EMG devices differ in channel count and electrode placement, and electrode placement affects the measured signal features~\cite{douglas2025electrodeerrors}. Since EMG reflects muscle activity over a spatial region, correlations between channels can help infer signals at other locations. The key is to infer these signals from a limited set of source channels while preserving correlations among the target channels~\cite{kim2026genenet,zhao2024etrgan}.

We propose Text2EMG, a framework for generating multichannel sEMG from action descriptions. Semantically adapted tokens condition hierarchical flow matching, and hand pose measurements guide training. Configuration-aware Ring adaptation extends synthesis to unobserved target electrodes.

\Needspace{3\baselineskip}
Our main contributions are:
\begin{enumerate}
    \item We introduce hierarchical flow matching with semantic adaptation. We tokenize the full action description and adapt its embeddings. The first flow predicts a low-rate activity drive from the resulting sequence to capture when muscles activate. The second queries the same tokens through cross-attention and uses the drive to guide sample-level synthesis of multichannel EMG.
    \item We introduce pose-guided motor consistency during training. A frozen teacher maps generated EMG and paired hand pose measurements into a shared motor representation space. We train the generator to match the corresponding representations.
    \item We introduce configuration-aware Ring adaptation to model interchannel spatial correlations using ring electrode coordinates. We estimate envelopes and band statistics at target positions from the source channels and use correlated carriers to synthesize signals at unobserved target electrodes.
\end{enumerate}
\section{Related Work}
\label{sec:related_work}

This section reviews text-conditioned generation, physiological signal synthesis, and EMG modeling and generation.

\subsection{Text-Conditioned Generation}

Natural language commonly specifies output content in image, video, and speech synthesis~\cite{rombach2022latentdiffusion,ho2022videodiffusion,ren2021fastspeech2}. For time series, BRIDGE refines descriptions iteratively to build training pairs~\cite{li2025bridge}, and Woo et al. collect text--series pairs for conditional diffusion~\cite{woo2025textconditionedts}. VerbalTS and GALA use descriptive semantics through multi-focal alignment and generation-aware representation learning, respectively~\cite{gu2025verbalts,zhang2026gala}.

To model temporal structure, T2S uses a length-adaptive latent space for high-resolution synthesis~\cite{ge2025t2s}. CodeTS uses executable code~\cite{yuan2026codets}, and ShapeLex combines local shape symbols with global scale modeling~\cite{wei2026shapelex}. MotionHiFlow uses flow matching to refine text-conditioned motion from coarse to fine scales~\cite{li2026motionhiflow}. For multichannel EMG, one flow predicts a frame-level activity drive from adapted tokens, and the next uses both to synthesize waveforms.

\subsection{Conditional Physiological Signal Generation}

Clinical reports guide multilead ECG synthesis through autoregressive prediction of discrete codes in Text-to-ECG~\cite{chung2023texttoecg} and latent diffusion with patient information in DiffuSETS~\cite{lai2025diffusets}. Concept2Brain synthesizes EEG responses from text or image semantics~\cite{santosmayo2026concept2brain}. SE-Diff also brings physiological simulation and clinical knowledge into ECG generation~\cite{wang2026sediff}.

In multichannel EEG, diffusion models combine task conditions with dynamic electrode topology~\cite{liao2026dttd}, and coordinate-queryable neural fields reconstruct signals at target electrodes from sparse observations~\cite{liu2026coordinateeegsr}. Hand EMG synthesis likewise needs to capture the described movement and electrode-dependent channel relationships.

\subsection{EMG Signal Modeling and Generation}

AEMG tokenizes muscle contractions for large-scale self-supervised learning of cross-device representations~\cite{huang2026aemg}. Cross-user decoding at scale~\cite{kaifosh2025neuromotor} and the synchronized EMG--pose benchmark emg2pose~\cite{salter2024emg2pose} support motor representation learning and evaluation. CPEP and EMBridge improve gesture generalization through EMG--pose alignment~\cite{cui2025cpep,cui2026embridge}. Other work regresses wrist motion from EMG using attention-based feature fusion~\cite{xiang2026wristmotion}, while a multiscale attention network has been studied for gesture recognition with a portable armband~\cite{chen2025multiscalearmband}. These studies broaden EMG-based motor decoding. In our work, paired hand pose measurements provide motor-consistency supervision during training.

LLM-sEMG and EmgMotionLM use language models for activity recognition and upper-limb motion estimation, respectively~\cite{wang2026llmsemg,liu2026emgmotionlm}. A lightweight vision-language model has also been used to guide EMG gesture recognition~\cite{dere2025vlmsemg}. For bidirectional retrieval, MyoSem builds semantic prototypes from multi-view descriptions and uses semantic queries to aggregate local EMG features~\cite{wang2026myosem}. We use tokens from the full action description to control waveform synthesis.

EMG waveform generation has largely focused on data augmentation. Early methods used single-window generation, adversarial training, and autoregressive modeling~\cite{campbell2020emggeneration,coelho2023wgangp,gouda2023emgsynthesis,bird2021gpt2biosignals}. Later work uses patch-based diffusion (PatchEMG)~\cite{xiong2024patchemg}, class-conditioned flow matching (EMGFlow)~\cite{jiang2026emgflow}, or diffusion guided by task representations (SASG-DA)~\cite{liu2026sasgda}. Generation conditions also include existing EMG~\cite{xu2025chatemg}, hand-joint trajectories~\cite{wang2026goldmine}, and acoustic speech with EGG for silent-speech interfaces~\cite{ullah2026speech2emg}. Some generators draw on neuromechanical simulation~\cite{ma2024neuromotion}, biophysical parameters~\cite{ma2025biomime}, or muscle synergy priors~\cite{li2026mscgan,su2026diffspksync}.

High-density sEMG compression and signal restoration have also been studied with hybrid networks~\cite{zhao2025hdsemgcore}. Other spatial recovery methods use inpainting for missing muscle-activity maps~\cite{ghaderi2017missingchannels}, low-rank completion for corrupted high-density EMG maps~\cite{jin2026alfsvt}, or direct reconstruction of missing-channel waveforms~\cite{zhao2024etrgan,zhao2026repaint}. GenENet infers activity beyond the coverage of sparse wearable sensors~\cite{kim2026genenet}. We use spatial correlations and electrode coordinates to synthesize unobserved target channels from generated source waveforms.

\section{The Proposed Method}
\label{sec:method}

\begin{figure*}[!t]
\centering
\includegraphics[width=\textwidth]{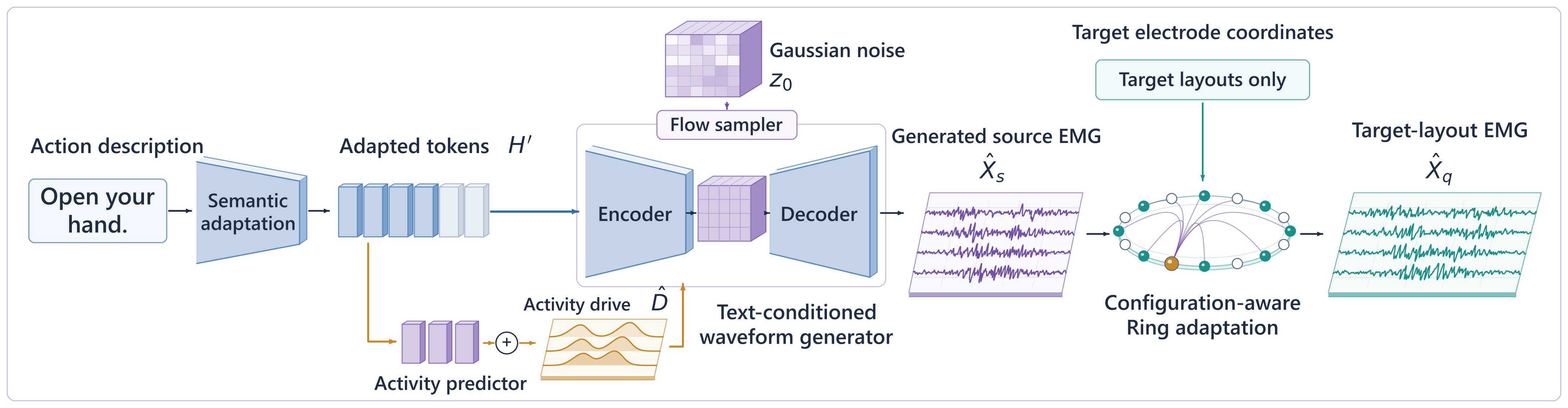}
\caption{Text2EMG inference pipeline. Waveform sampling starts from Gaussian noise and is conditioned on adapted action-description tokens and the predicted low-rate activity drive. Standard generation outputs source waveforms in the fixed configuration. Ring adaptation uses electrode coordinates to synthesize additional target channels. Pose/Glove data provide training supervision.}
\label{fig:framework}
\end{figure*}

As shown in Fig.~\ref{fig:framework}, Text2EMG uses a full hand-action description to generate multichannel sEMG. The first flow predicts a frame-level activity drive from the description. The second uses both the drive and the full token sequence to generate waveforms. Paired hand pose measurements provide motor-consistency supervision during training. Configuration-aware Ring adaptation uses the generated source waveforms to synthesize signals at unobserved target electrodes.

\subsection{Problem Statement with Generative Framework}
\label{subsec:problem}
Our task is to generate multichannel sEMG for a described hand action at a fixed set of source electrodes. Given a target layout, we also synthesize its channels from the generated source waveforms and electrode coordinates. Let \(p\) denote the description and \(X_s\in\mathbb R^{C\times T}\) the waveform with \(C\) channels and \(T\) samples in source configuration \(U_s\). Synchronized kinematics \(P\in\mathbb R^{d_p\times F}\) provide training and evaluation targets across \(d_p\) dimensions and \(F\) frames, with \(V\in\{0,1\}^{F}\) marking valid frames. For \(N\) examples, the training set is
\begin{equation}
\label{eq:training-set}
\mathcal S_{\mathrm{train}}
=\{(p_i,X_{s,i},P_i,V_i;U_{s,i})\}_{i=1}^{N}.
\end{equation}
For \(Q\) query electrodes at coordinates \(U_q\), source generation and target synthesis are given by
\begin{equation}
\label{eq:generation-maps}
\begin{gathered}
\hat X_s=G_{\Theta}(p,\epsilon;U_s)\in\mathbb R^{C\times T},
\\
\hat X_q=\mathcal R_{\phi}(\hat X_s;U_s,U_q,\xi)
\in\mathbb R^{Q\times T}.
\end{gathered}
\end{equation}
The first mapping defines standard generation, with \(U_s\) after the semicolon denoting the fixed model configuration. The second applies to target-electrode synthesis (Section~\ref{subsec:channel-adaptation}). Parameters \(\Theta\) and \(\phi\) belong to the two modules; \(\epsilon\sim\mathcal N(0,I)\) initializes the waveform flow, and \(\xi\) supplies spatial-carrier randomness.

Inspired by how MotionHiFlow generates motion at different temporal scales~\cite{li2026motionhiflow}, we model the timing of muscle activity separately from the sample-level waveform. Both stages use conditional flow matching~\cite{lipman2023flowmatching}. The first predicts a 25~Hz activity drive \(\hat D\) from the full adapted token sequence \(H'\). The second synthesizes waveforms under condition \(c=(H',\hat D)\) (Section~\ref{subsec:text-flow}). For waveform optimization, source signals are embedded in a periodic state \(Y=\mathcal T_{U_s}(X_s)\), retaining measured waveforms at source anchors. The source readout satisfies \(\mathcal D_{U_s}(Y)=X_s\). For \(t\sim\mathcal U[0,1]\), the waveform flow follows a linear path from Gaussian noise to the target state:
\begin{equation}
\label{eq:waveform-path}
\begin{gathered}
z_t=(1-t)\epsilon+tY,\\
u_t=\frac{\mathrm d z_t}{\mathrm dt}=Y-\epsilon.
\end{gathered}
\end{equation}
The conditional velocity field \(v_\theta(z_t,t;c)\) is learned with these text conditions and motor-consistency supervision. Section~\ref{subsec:training-inference} gives the periodic-state implementation, velocity parameterization, and optimization.

\subsection{Hierarchical Flow Matching with Semantic Adaptation}
\label{subsec:text-flow}
\begin{figure*}[!t]
\centering
\includegraphics[width=\textwidth]{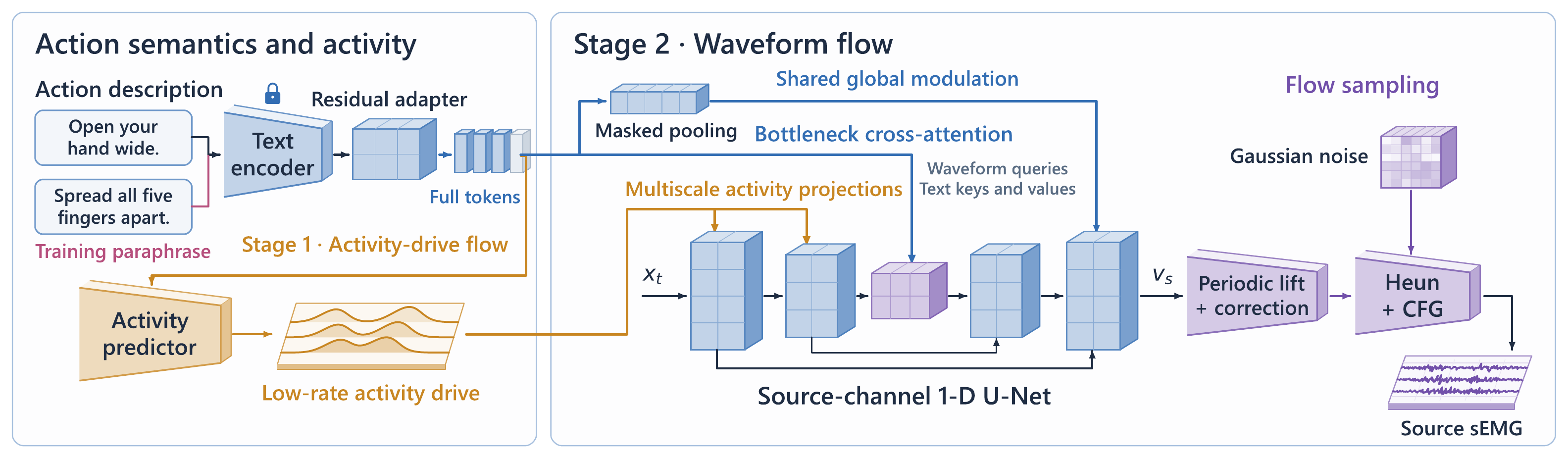}
\caption{Hierarchical flow matching with semantic adaptation. The first flow predicts the activity drive from adapted tokens. The second reads the same sequence through cross-attention and injects the drive at multiple scales. The U-Net reads the source channels \(x_t=\mathcal D_{U_s}(z_t)\) from the periodic state. Predicted velocities are lifted to the periodic state with off-anchor correction before Heun integration with classifier-free guidance.}
\label{fig:token_generation}
\end{figure*}

In the waveform flow, the activity drive guides the timing of muscle activity, and the adapted token sequence carries the action information from the description (Fig.~\ref{fig:token_generation}).

\subsubsection{Action-semantic adaptation and token representations}
A frozen MacBERT encoder~\cite{cui2020macbert} embeds each token of the full description in context to obtain \(H\). A residual semantic adapter preserves the sequence and produces
\begin{equation}
\label{eq:semantic-adapter}
H'=\big[H+\mathcal A_{\omega}(H)\big]\odot M_{\mathrm{text}},
\end{equation}
where \(\mathcal A_\omega\) is a bottleneck multilayer perceptron with layer normalization, and \(M_{\mathrm{text}}\) is a valid-token mask. Bidirectional contrastive and cosine losses align the masked pooled representations of descriptions and paraphrases of the same action. An identity penalty keeps adapted tokens close to their pretrained embeddings. Generation retains the full sequence \(H'\).

\subsubsection{Two-stage flow matching and multiscale conditioning}
The first flow predicts a frame-level activity drive \(\hat D\) from \(H'\), using encoded framewise root-mean-square (RMS) envelopes as targets \(D\) (Section~\ref{subsec:drive-learning}). The second combines \(H'\) and \(\hat D\) to generate sample-level waveforms.

At the U-Net bottleneck, waveform features \(F_b\) query the full adapted token sequence \(H'\):
\begin{equation}
\label{eq:token-waveform-attention}
\begin{aligned}
A_{\mathrm{text}}&=\operatorname{MHA}(F_b^\top,H',H';M_{\mathrm{text}}),\\
F_b'&=F_b+\operatorname{SA}(F_b)+b\,\operatorname{LN}(A_{\mathrm{text}})^\top.
\end{aligned}
\end{equation}
MHA denotes multihead cross-attention with padded tokens masked. SA and LN denote temporal self-attention and layer normalization. Pooled tokens and temporal drive statistics modulate the generator globally.

The input layer and first two down blocks receive the drive at their respective temporal lengths \(L_\ell\),
\begin{equation}
\label{eq:multiscale-drive}
F'_\ell=F_\ell+b\,P_\ell\!\left(\operatorname{Interp}_{L_\ell}(\hat D)\right).
\end{equation}
Here, \(P_\ell\) is a zero-initialized convolutional projection, \(\operatorname{Interp}\) is linear interpolation along time, and \(b\) indicates whether conditioning is retained.

\subsection{Pose-Guided Motor Consistency}
\label{subsec:pose-guidance}
\begin{figure}[!t]
\centering
\includegraphics[width=\columnwidth]{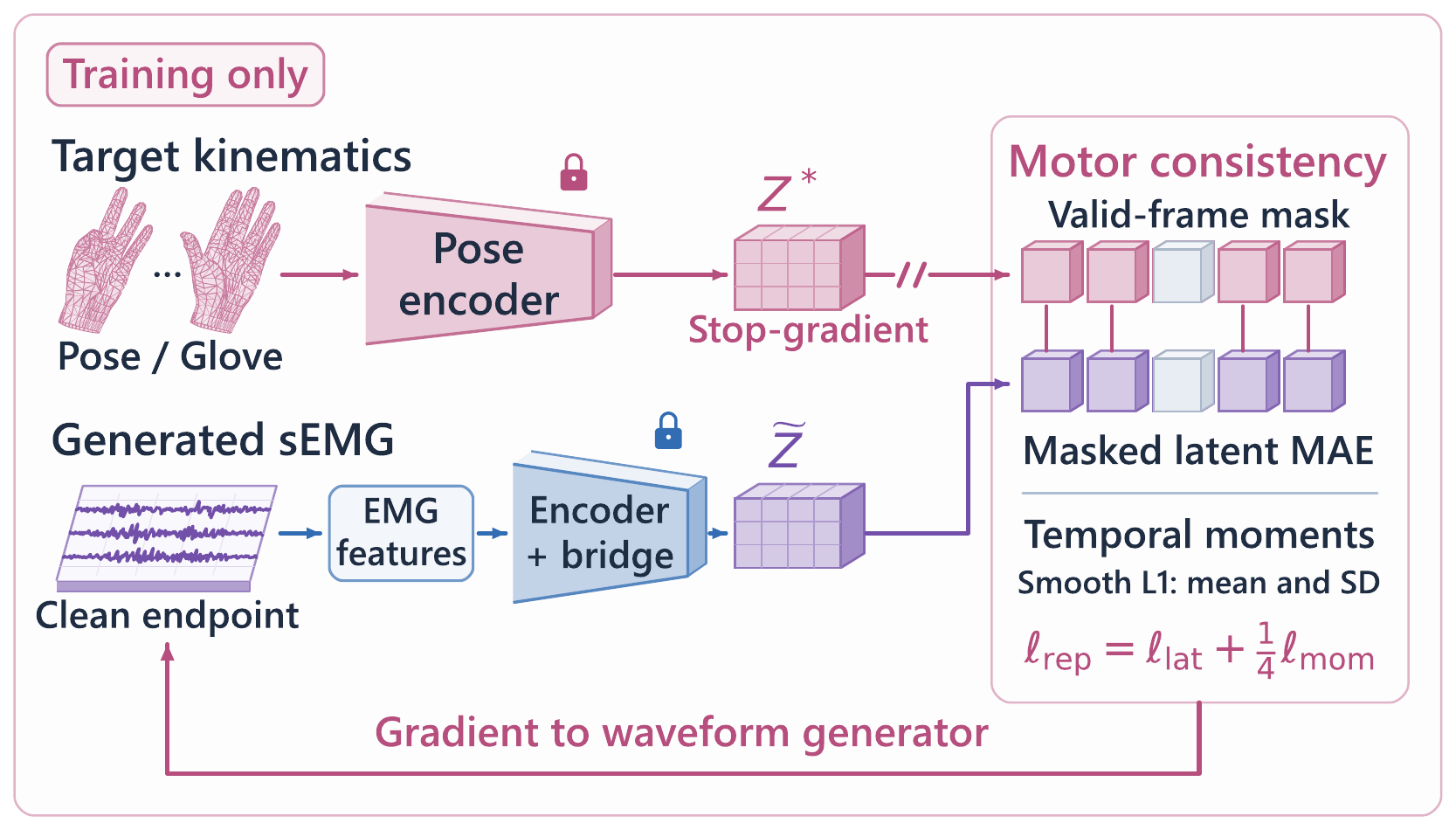}
\caption{Pose-guided motor consistency during training. Frozen encoders map target Pose/Glove kinematics and generated clean endpoint estimates into a shared representation space. Valid-frame masks select latent-matching terms, and temporal-moment matching constrains the mean and standard deviation. Gradients pass through the generated-EMG path to the generator, with detached target representations. Hand meshes and signals are schematic.}
\label{fig:pose_consistency}
\end{figure}

In CPEP and EMBridge, learning from paired pose and EMG improves gesture recognition generalization~\cite{cui2025cpep,cui2026embridge}. We use paired hand pose measurements as a reference for the motor content of generated sEMG (Fig.~\ref{fig:pose_consistency}). The teacher learns temporal encodings through masked reconstruction and maps EMG embeddings into the pose space. During generator training, we use the frozen teacher to match representations of the predicted clean waveform and the paired hand pose measurements. EMG features comprise log envelopes, relative cross-channel amplitudes, and temporally centered activity.

Let \(T_P\) and \(T_E\) denote the kinematic encoder and EMG mapping. A clean waveform estimate and its teacher representation are obtained from the current flow state:
\begin{equation}
\label{eq:pose-endpoint}
\begin{gathered}
\tilde X_1=\mathcal D_{U_s}
\big[z_t+(1-t)v_{\theta}(z_t,t;H',\hat D)\big],
\\
Z^{*}=T_P(P,V),\quad \tilde Z=T_E(\tilde X_1).
\end{gathered}
\end{equation}
Mapping valid frames to the latent resolution gives \(M_Z\). We jointly constrain pointwise representations and temporal statistics:
\begin{equation}
\label{eq:pose-loss}
\begin{aligned}
\ell_{\mathrm{rep}}(\tilde Z,Z^{*};M_Z)
={}&\operatorname{MAE}_{M_Z}(\tilde Z,Z^{*})\\
&+\frac14\big[
\operatorname{SL1}(\mu_{\tilde Z},\mu_{Z^{*}})\\
&+\operatorname{SL1}(\sigma_{\tilde Z},\sigma_{Z^{*}})
\big],\\
\mathcal L_{\mathrm{pose}}
={}&\mathbb E_{t\geq0.5,\,b=1}
\big[\ell_{\mathrm{rep}}(\tilde Z,Z^{*};M_Z)\big].
\end{aligned}
\end{equation}
MAE is averaged over valid frames and feature dimensions, \(\mu\) and \(\sigma\) are temporal moments over valid frames, and SL1 denotes mean Smooth L1 loss. The condition \(b=1\) indicates retained text conditioning. Teacher parameters remain frozen while gradients pass through \(\tilde X_1\) to the generator.

\subsection{Configuration-Aware Ring Adaptation}
\label{subsec:channel-adaptation}
\begin{figure*}[!t]
\centering
\includegraphics[width=\textwidth]{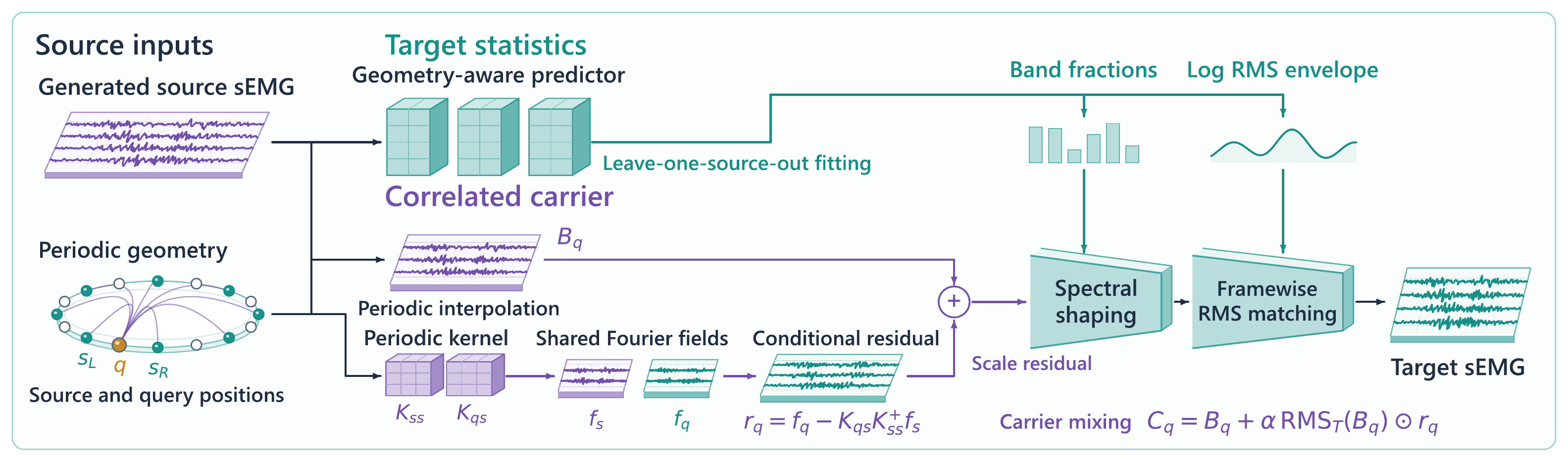}
\caption{Configuration-aware Ring adaptation. Periodic geometry and source statistics predict query log RMS envelopes and band energy fractions. Shared Fourier coefficients produce correlated source and query fields. The conditional residual is mixed with an interpolated source carrier. Spectral shaping precedes framewise RMS matching. Leave-one-source-out fitting and validation determine the statistics predictor and carrier mixing strength. Target channels provide evaluation references.}
\label{fig:ring_adaptation}
\end{figure*}

Coordinate-queryable EEG reconstruction~\cite{liu2026coordinateeegsr} motivates using target electrode positions as queries. For electrodes arranged in a ring, the synthesized waveforms need to reflect activity at each position and correlations across channels. Ring adaptation uses periodic coordinates and generated source waveforms to predict activity statistics at each target and construct correlated carriers (Fig.~\ref{fig:ring_adaptation}). Let \(\hat X_r\) denote the ring channels of the generated source waveforms, with coordinates \(U_r\).

For a query \(q\), periodic distances to the neighboring source electrodes define interpolation weights \(W\). The coordinate network predicts log-envelope and spectral statistics:
\begin{equation}
\label{eq:coordinate-statistics}
\begin{aligned}
(\hat a_q,\hat\beta_q)
=S_{\phi}\big(&
\log\operatorname{RMS}_{K}(\hat X_r),\\
&\log\operatorname{BandFrac}(\hat X_r),U_r,q
\big).
\end{aligned}
\end{equation}
Here, \(\hat a_q\) is the log envelope and \(\hat\beta_q\) contains log energy fractions in six bands bounded by 0, 20, 60, 150, 300, 500, and 1000~Hz. A distance gate modulates interpolation residuals. Training withholds one source channel and predicts its statistics from the others by minimizing envelope and spectral absolute errors.

A periodic kernel describes cross-channel stochastic variation:
\begin{equation}
\label{eq:periodic-kernel}
\begin{gathered}
\kappa(u,v)=\sum_{h=0}^{H_k}w_h
\cos\big(2\pi h(u-v)\big),
\\ w_h\geq0,\quad \sum_h w_h=1.
\end{gathered}
\end{equation}
where \(u,v\in[0,1)\) and \(H_k=\lfloor R/2\rfloor\). Nonnegative least squares fits weights to training-source correlations, followed by normalization. Shared random Fourier coefficients are colored by the mean power spectrum of normalized source signals, producing fields \(f_s\) and \(f_q\). The residual is constructed from Gaussian conditioning~\cite{rasmussen2006gpml}:
\begin{equation}
\label{eq:conditional-carrier}
\begin{aligned}
r_q&=f_q-K_{qs}K_{ss}^{+}f_s,\\
B_q&=W\hat X_r,\\
C_q&=B_q+\alpha\,\operatorname{RMS}_{T}(B_q)\odot r_q.
\end{aligned}
\end{equation}
The matrices \(K_{ss}\) and \(K_{qs}\) contain source--source and query--source kernel values, and \((\cdot)^+\) denotes the pseudoinverse. Shared coefficients induce cross-channel stochastic dependence. The mixing strength \(\alpha\) is selected by minimizing the mean absolute correlation-matrix error in leave-one-source-out validation.

Spectral shaping using \(\hat\beta_q\) precedes framewise RMS matching using \(\hat a_q\):
\begin{equation}
\label{eq:spatial-render}
\begin{aligned}
g_{q,b}&=\operatorname{clip}_{[1/4,4]}
\sqrt{\frac{\exp(\hat\beta_{q,b})}
{\max(\operatorname{BandFrac}_b(C_q),10^{-10})}},\\
\hat x(q)&=\mathcal M_{\hat a_q}
\big(\mathcal S_{\hat\beta_q}(C_q)\big).
\end{aligned}
\end{equation}
The operator \(\mathcal S\) multiplies Fourier coefficients in band \(b\) by \(g_{q,b}\), and \(\mathcal M\) matches frame amplitudes to predicted RMS values. Waveforms \(\hat x(q)\) form \(\hat X_q\). This coordinate-conditioned readout is denoted Conditional Ring in the experiments.

\subsection{Training and Inference}
\label{subsec:training-inference}
Training first learns the semantic adapter, pose teacher, and activity drive model, then fixes them during waveform-generator training. The Ring module is fitted separately using source data. Algorithm~\ref{alg:text2emg} summarizes waveform-generator training.

\subsubsection{Activity drive learning}
\label{subsec:drive-learning}
Drive targets are derived from framewise RMS envelopes. For frame length \(K\),
\begin{equation}
\label{eq:drive-target}
\begin{gathered}
E_{c,f}
=\sqrt{\frac{1}{K}\sum_{j=0}^{K-1}X_{s,c,fK+j}^{\,2}+\eta},
\\
D=B_{\mathrm{enc}}(E)\in\mathbb R^{d_D\times F},
\end{gathered}
\end{equation}
where \(F=\lfloor T/K\rfloor\) and \(\eta>0\) ensures numerical stability. Encoder \(B_{\mathrm{enc}}\) projects channels into a nonnegative representation and is trained by envelope-reconstruction mean absolute error (MAE), supplying a drive target \(D\) for each window.

The activity-drive flow \(f_\psi\) adaptively gates a pooled-semantics-conditioned temporal-convolution branch and a token-attention branch. For \(t\sim\mathcal U[0,1]\) and \(\epsilon_D\sim\mathcal N(0,I)\), its objective is
\begin{equation}
\label{eq:drive-flow}
\begin{gathered}
d_t=(1-t)\epsilon_D+tD,\\
\mathcal L_{\mathrm{drive}}
=\mathbb E\!\left[
\frac{\|f_{\psi}(d_t,t;H')-(D-\epsilon_D)\|_F^2}{d_DF}
\right].
\end{gathered}
\end{equation}

\subsubsection{Waveform-generator optimization}
DenseRingFlow uses \(G\) grid locations on periodic coordinates. Of the \(C\) source channels, \(R\) are ring channels, giving \(S=G+C-R\) state channels with the remaining \(C-R\) appended directly. Source envelopes and periodic interpolation construct a dense target \(Y=\mathcal T_{U_s}(X_s)\in\mathbb R^{S\times T}\), retaining measured waveforms at source anchors. The readout satisfies \(\mathcal D_{U_s}(Y)=X_s\). The Ring module (Section~\ref{subsec:channel-adaptation}) synthesizes target waveforms from generated source waveforms and electrode coordinates.

The velocity combines source-channel prediction, a lifting operator \(\mathcal U_{U_s}\), and an off-anchor correction:
\begin{equation}
\label{eq:waveform-velocity}
\begin{aligned}
v_{\theta}(z,t;c)
&=\mathcal U_{U_s}\!\left[
v_{\mathrm{UNet}}(\mathcal D_{U_s}(z),t;c)\right]\\
&\quad+M_{\mathrm{off}}\odot\Delta_{\theta}(z,t;c).
\end{aligned}
\end{equation}
The 1-D U-Net follows the PatchEMG design used in EMGFlow~\cite{xiong2024patchemg,jiang2026emgflow} and predicts velocity from the source readout. Lifting preserves velocities at source anchors and non-ring channels. The mask \(M_{\mathrm{off}}\) restricts the periodic-convolution correction \(\Delta_\theta\) to off-anchor positions. The source dynamics thus satisfy \(\mathcal D_{U_s}v_\theta(z,t;c)=v_{\mathrm{UNet}}(\mathcal D_{U_s}(z),t;c)\).

The main flow loss acts on source velocities. The auxiliary loss at off-anchor positions trains the U-Net through lifting.
\begin{equation}
\label{eq:waveform-losses}
\begin{aligned}
\mathcal L_{\mathrm{FM}}
&=\mathbb E\!\left[
\frac{\|\mathcal D_{U_s}(v_{\theta})
-\mathcal D_{U_s}(u_t)\|_F^2}{CT}
\right],\\
\mathcal L_{\mathrm{ring}}
&=\mathbb E\!\left[
\frac{\|M_{\mathrm{off}}\odot(v_{\theta}-u_t)\|_F^2}
{(G-R)T}
\right].
\end{aligned}
\end{equation}
At the same state and flow time, the correct condition and a different-action condition yield per-sample source errors \(e^+\) and \(e^-\). We add
\begin{equation}
\label{eq:condition-margin}
\mathcal L_{\mathrm{margin}}
=\mathbb E\big[\max(0,m+e^{+}-e^{-})\big],
\end{equation}
where \(m\) is a margin. Applied to samples retaining text conditioning, this loss encourages lower error under the correct condition. The full generator objective is
\begin{equation}
\label{eq:generator-objective}
\mathcal L_{\mathrm{gen}}
=\mathcal L_{\mathrm{FM}}
+\lambda_r\mathcal L_{\mathrm{ring}}
+\lambda_m\mathcal L_{\mathrm{margin}}
+\lambda_p\mathcal L_{\mathrm{pose}}.
\end{equation}
The \(\lambda\) coefficients weight the constraints. Randomly dropping text and drive conditions trains conditional and unconditional velocity predictions.

\subsubsection{Sampling and readout}
At inference, Euler integration from zero and nonnegative clipping produce a deterministic \(\hat D\); random waveform initialization provides sample variation. The waveform flow uses classifier-free guidance~\cite{ho2022classifierfree}:
\begin{equation}
\label{eq:guided-sampling}
\begin{aligned}
v^{(w)}(z,t)
&=v_{\theta}(z,t;\varnothing)\\
&\quad+w\big[v_{\theta}(z,t;H',\hat D)\\
&\quad-v_{\theta}(z,t;\varnothing)\big],\\
\frac{\mathrm dz_t}{\mathrm dt}
&=v^{(w)}(z_t,t),\qquad z_0\sim\mathcal N(0,I).
\end{aligned}
\end{equation}
Here, \(\varnothing\) denotes dropped conditions and \(w\) is the guidance scale. Heun integration advances the state to \(t=1\), yielding \(\hat X_s=\mathcal D_{U_s}(z_1)\). Standard generation outputs these fixed-configuration waveforms; when target channels are required, Ring synthesis follows using source waveforms and query coordinates.

\begin{table}[!t]
\refstepcounter{algorithm}
\label{alg:text2emg}
\hrule
\smallskip
\textbf{Algorithm~\thealgorithm} Waveform Generator Training of Text2EMG
\par\smallskip\hrule\smallskip
\begin{algorithmic}[1]
\small
\REQUIRE Training set \(\mathcal S_{\mathrm{train}}\); pretrained text-conditioning modules, activity-drive module, and pose teacher.
\ENSURE Trained waveform velocity field \(v_\theta\).
\STATE Freeze the text encoder, semantic adapter, drive module, and pose teacher.
\FOR{each training iteration}
\STATE Sample a minibatch \((p,X_s,P,V;U_s)\), \(t\sim\mathcal U[0,1]\), \(\epsilon\sim\mathcal N(0,I)\), and condition-retention indicator \(b\).
\STATE Obtain \(H'\) and \(\hat D\) from the frozen conditioning modules.
\STATE Form \(Y=\mathcal T_{U_s}(X_s)\) and obtain \(z_t,u_t\) by~\eqref{eq:waveform-path}.
\STATE Set \(c=(H',\hat D)\) if \(b=1\), or \(c=\varnothing\) otherwise.
\STATE Predict velocity \(v\leftarrow v_\theta(z_t,t;c)\).
\STATE Compute \(\mathcal L\leftarrow\mathcal L_{\mathrm{FM}}+\lambda_r\mathcal L_{\mathrm{ring}}+\lambda_m\mathcal L_{\mathrm{margin}}\).
\IF{any samples satisfy \(t\geq0.5\) and \(b=1\)}
\STATE Compute \(\mathcal L_{\mathrm{pose}}\) on these samples through the frozen teacher using \eqref{eq:pose-endpoint}--\eqref{eq:pose-loss}.
\STATE \(\mathcal L\leftarrow\mathcal L+\lambda_p\mathcal L_{\mathrm{pose}}\).
\ENDIF
\STATE Update generator parameters \(\theta\) using \(\nabla_\theta\mathcal L\).
\ENDFOR
\STATE \textbf{return} \(v_\theta\).
\end{algorithmic}
\smallskip\hrule
\end{table}

\section{Experiments}
\label{sec:experiments}

On EMG2POSE and NinaPro-DB2, we evaluate overall synthesis fidelity, text control through adapted tokens and activity drive, pose-guided motor consistency, and electrode configuration adaptation.

\subsection{Experimental Settings}
\label{sec:exp_setup}
\subsubsection{Data and Annotation}
The compound-action tasks in EMG2POSE complement the individually repeated hand actions in NinaPro-DB2, allowing us to evaluate synthesis across these two movement settings. Both datasets pair measured sEMG with hand pose measurements and use different electrode configurations, supporting evaluation of motor consistency and configuration adaptation. EMG2POSE~\cite{salter2024emg2pose} uses an sEMG-RD wristband and provides joint angles (Pose). NinaPro-DB2~\cite{atzori2014ninapro} uses Delsys Trigno Wireless electrodes and CyberGlove II measurements (Glove). Its circumferential forearm channels form the ring subset. Table~\ref{tab:exp_data} summarizes the subsets used here.

\begin{table}[!t]
\caption{Dataset subsets used in the experiments.}
\label{tab:exp_data}
\centering
\begingroup
\footnotesize
\setlength{\tabcolsep}{2.2pt}
\renewcommand{\arraystretch}{1.12}
\begin{tabular}{@{}lrr@{}}
\hline
Item & EMG2POSE & NinaPro-DB2\\
\hline
Native channels & 16 & 12\\
Ring channels & 16 & 8\\
Action classes & 20 & 40\\
Action descriptions & 80 & 160\\
Training windows & 6745 & 5626\\
Validation windows & 1140 & 947\\
Test windows & 3374 & 2815\\
Kinematic dimensions & 20 & 22\\
\hline
\end{tabular}
\endgroup
\end{table}

Each window inherits the description of its action stage in EMG2POSE or its gesture class in NinaPro-DB2. Each action has one canonical description, two lexical paraphrases, and one syntactic paraphrase. Canonical descriptions train the generator. The first lexical set trains semantic adaptation, and the remaining paraphrases support evaluation.

Table~\ref{tab:exp_paraphrase_examples} gives example descriptions for bottle opening and the close/far poke--pinch sequence. Fig.~\ref{fig:exp_paraphrases} uses 2.048-s test windows from the corresponding gesture trials and action stages. Lexical substitutions change word choice, while syntactic rewrites change sentence structure, preserving action content, order, participating fingers, and distance conditions.

\begin{table*}[!t]
\caption{Examples of action-description paraphrases.}
\label{tab:exp_paraphrase_examples}
\centering
\begingroup
\footnotesize
\setlength{\tabcolsep}{4pt}
\renewcommand{\arraystretch}{1.1}
\begin{tabular}{@{}p{0.09\textwidth}p{0.43\textwidth}p{0.43\textwidth}@{}}
\hline
Variant & NinaPro-DB2 & EMG2POSE\\
\hline
Canonical & The thumb, index finger, and middle finger form a three-finger grasp to grip a bottle cap and open the bottle. & The hand performs a single-finger poke followed by a fingertip pinch, once at close range and once at far range.\\
Lexical 1 & The thumb, index finger, and middle finger make a three-finger grasp to grip a bottle cap and perform a bottle-opening action. & The hand carries out a single-finger tap followed by a fingertip pinch, once at close range and once at far range.\\
Lexical 2 & Use the thumb, index finger, and middle finger for a three-finger grip; grasp the bottle cap, then open the bottle. & The hand executes a single-finger poke and a pinch with the fingertips in sequence, once each at close and far ranges.\\
Syntactic & Form a three-finger grasp with the thumb, index finger, and middle finger, grip the bottle cap, and open the bottle. & The hand first performs a single-finger tap, then a fingertip pinch, and repeats the sequence at close and far ranges.\\
\hline
\end{tabular}
\par\smallskip
\begin{minipage}{0.98\textwidth}
Canonical descriptions train the generator. Lexical 1 pairs with the canonical text for semantic adaptation; Lexical 2 and Syntactic are held out for paraphrase evaluation.
\end{minipage}
\endgroup
\end{table*}

Signals sampled at 2~kHz are center-cropped to $T=4096$ samples (2.048~s). Kinematics are averaged over $K=80$ samples, yielding $F=51$ frames at 25~Hz, with masks marking valid frames. Fixed amplitude scaling is reversed before evaluation. Action-stratified splitting groups windows by recording or trial, targeting a 6:1:3 train/validation/test ratio. The splits share participants and cover all action classes.

\subsubsection{Implementation and Training Details}
Table~\ref{tab:exp_settings} summarizes the implementation, training, and sampling settings for Text2EMG on both datasets.

\begin{table}[!t]
\caption{Text2EMG implementation settings.}
\label{tab:exp_settings}
\centering
\begingroup
\footnotesize
\begin{tabular*}{\columnwidth}{@{\extracolsep{\fill}}lr@{}}
\hline
Setting & Value\\
\hline
Text encoder & MacBERT-base (frozen)\\
Waveform optimizer & AdamW\\
Learning rate / weight decay & $3\times10^{-4}$ / $10^{-4}$\\
Effective batch size & 32\\
Epoch limit / early-stop patience & 60 / 8 epochs\\
Checkpoint selection & \shortstack[r]{Lowest flow-matching error\\(validation source channels)}\\
Loss weights $\lambda_r,\lambda_m$ / margin $m$ & 0.05 each / 0.02\\
Pose-loss weight $\lambda_p$ (EMG2POSE / DB2) & 0.20 / 0.05\\
Activity-drive / waveform sampling & 16 Euler / 16 Heun steps\\
Classifier-free guidance scale (waveform) & 2.0\\
\hline
\end{tabular*}
\endgroup
\end{table}

\subsubsection{Baselines}
We adapt T2S~\cite{ge2025t2s}, VerbalTS~\cite{gu2025verbalts}, DiffuSETS~\cite{lai2025diffusets}, PatchEMG~\cite{xiong2024patchemg}, EMGFlow~\cite{jiang2026emgflow}, and Auto-TTE~\cite{chung2023texttoecg} to text-conditioned sEMG generation, matching the action-description inputs, channel layouts, and window length to this task. All methods use the same data splits and evaluation metrics.

\subsubsection{Signal Fidelity}
Each channel contributes log RMS over the full window, four log mean band powers, and mean and median frequencies to $\phi(X)\in\mathbb R^{7C}$. Evaluation uses Hann-windowed bands $[20,60)$, $[60,150)$, $[150,300)$, and $[300,450)$~Hz. Ring spectral shaping uses the six bands in Section~\ref{subsec:channel-adaptation}. Normalization is fitted on training data. For real and generated feature statistics $(\mu_r,\Sigma_r)$ and $(\mu_g,\Sigma_g)$, the Fr\'echet distance~\cite{heusel2017fid} gives
\begin{equation}
\begin{aligned}
\operatorname{PhysioFID}
&=\|\mu_r-\mu_g\|_2^2\\
&\quad+\operatorname{tr}\big[\Sigma_r+\Sigma_g
-2(\Sigma_r^{1/2}\Sigma_g\Sigma_r^{1/2})^{1/2}\big].
\end{aligned}
\label{eq:physiofid}
\end{equation}
Envelope, band-power, and channel-correlation errors are
\begin{equation}
\begin{aligned}
E_{\mathrm{env}}&=\frac1{NCF}\sum_{i,c,f}
\left|\log_{\delta_E}E_{icf}-\log_{\delta_E}\hat E_{icf}\right|,\\
E_{\mathrm{band}}&=\frac1{NCB}\sum_{i,c,b}
\left|\log_{\delta_P}Q_{icb}-\log_{\delta_P}\hat Q_{icb}\right|,\\
E_{\mathrm{corr}}&=\frac1{NC^2}\sum_{i,c,c'}
\left|R_i(c,c')-\hat R_i(c,c')\right|,
\end{aligned}
\label{eq:signal_errors}
\end{equation}
where $N$ counts test windows, $E$ is framewise RMS, $Q$ is mean band power, $B=4$, and $R_i=\operatorname{Corr}_t(X_i)$. We use $\log_\delta x=\log\max(x,\delta)$ with positive numerical floors $\delta_E,\delta_P$.

\subsubsection{Motor Consistency}
A separately trained, frozen motion decoder $O$ quantifies action information in the generated sEMG:
\begin{equation}
\begin{aligned}
e(X;P,V)&=
\frac{\sum_f V_f\sum_j\rho_j|O(X)_{jf}-P_{jf}|}
{d_p\sum_f V_f},\\
\operatorname{MAE}&=\frac1{|\mathcal I|}
\sum_{i\in\mathcal I}e(\hat X_i;P_i,V_i).
\end{aligned}
\label{eq:motion_mae}
\end{equation}
Here $\mathcal I$ contains records with valid kinematic frames. EMG2POSE uses $\rho_j=180/\pi$ to report degrees; DB2 uses $\rho_j=1/s_j$, where $s_j$ is the training kinematic scale. An additional frozen decoder with a different architecture provides independent MAE.

Tables bold the best values within each dataset and setting and display four decimal places; dashes indicate unavailable or inapplicable entries.

\subsection{Overall Generation Performance}
\label{sec:exp_overall}
Text2EMG achieves the lowest Physio-FID and motion MAE on both datasets (Table~\ref{tab:exp_overall}). It also leads on the remaining metrics except for envelope error on EMG2POSE, where T2S performs best.

\begin{table*}[!t]
\caption{Overall generation performance.}
\label{tab:exp_overall}
\centering
\begingroup\small
\setlength{\tabcolsep}{3pt}\renewcommand{\arraystretch}{1.15}
\begin{tabular*}{\textwidth}{@{\extracolsep{\fill}}l*{10}{r}@{}}\hline
Method & \multicolumn{5}{c}{\textit{EMG2POSE}} & \multicolumn{5}{c}{\textit{NinaPro-DB2}}\\
\cline{2-6}\cline{7-11}
 & FID$\downarrow$ & $E_{\rm env}\downarrow$ & $E_{\rm band}\downarrow$ & $E_{\rm corr}\downarrow$ & MAE$\downarrow$ & FID$\downarrow$ & $E_{\rm env}\downarrow$ & $E_{\rm band}\downarrow$ & $E_{\rm corr}\downarrow$ & Glove$\downarrow$\\\hline
T2S~\cite{ge2025t2s} & 357.0986 & \textbf{0.8968} & 1.7681 & 0.3006 & 21.6610 & 211.6045 & 0.8940 & 1.7369 & 0.1039 & 0.8073\\
VerbalTS~\cite{gu2025verbalts} & 956.6659 & 2.6643 & 5.2731 & 0.2205 & 21.5947 & 1781.6743 & 3.2534 & 6.6735 & 0.0937 & 1.3837\\
DiffuSETS~\cite{lai2025diffusets} & 122.1581 & 1.0083 & 1.7605 & 0.2047 & 21.0498 & 476.2119 & 1.4430 & 2.7862 & 0.2361 & 1.0515\\
PatchEMG-Text~\cite{xiong2024patchemg} & 140.5448 & 1.1078 & 1.7988 & 0.1899 & 20.3794 & 88.5778 & 0.9472 & 1.6567 & 0.0886 & 0.7762\\
EMGFlow-DDPM~\cite{jiang2026emgflow} & 126.5645 & 1.0889 & 1.7634 & 0.1790 & 20.0861 & 105.4277 & 1.0892 & 2.0051 & 0.0811 & 0.7573\\
EMGFlow-FM~\cite{jiang2026emgflow} & 106.6201 & 1.0889 & 1.7412 & 0.1728 & 20.6742 & 97.3462 & 1.0404 & 1.9038 & 0.0844 & 0.7405\\
Auto-TTE~\cite{chung2023texttoecg} & 105.1685 & 1.0899 & 2.1025 & 0.2320 & 20.1950 & 344.5723 & 1.6235 & 3.1626 & 0.2426 & 0.8410\\
Text2EMG & \textbf{49.3507} & 0.9734 & \textbf{1.5090} & \textbf{0.1701} & \textbf{17.0581} & \textbf{30.1429} & \textbf{0.8357} & \textbf{1.4670} & \textbf{0.0795} & \textbf{0.6322}\\
\hline\end{tabular*}
\endgroup
\end{table*}

\begin{figure*}[!t]
\centering
\includegraphics[width=0.96\textwidth]{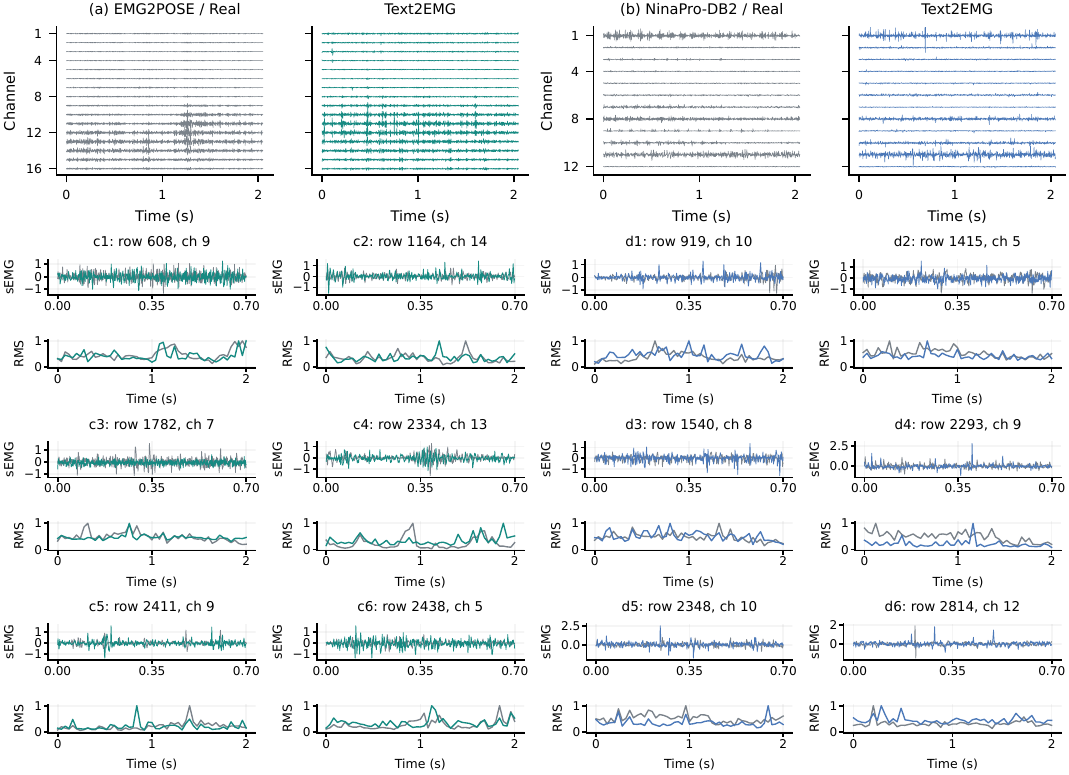}
\caption{Real and generated sEMG. (a), (b) Full-channel views for EMG2POSE and NinaPro-DB2. (c1)--(c6), (d1)--(d6) Six local waveform/RMS cases per dataset. Gray denotes real signals; teal and blue denote Text2EMG. Local waveform excerpts cover 0.7~s, and RMS traces cover the full window.}
\label{fig:exp_fidelity}
\end{figure*}

Fig.~\ref{fig:exp_fidelity} compares channel activity, local waveforms, and RMS trajectories. Examples are selected by envelope similarity. Full-channel views share amplitude scales, and RMS traces are individually peak-normalized.

\begin{figure}[!t]
\centering
\includegraphics[width=\columnwidth]{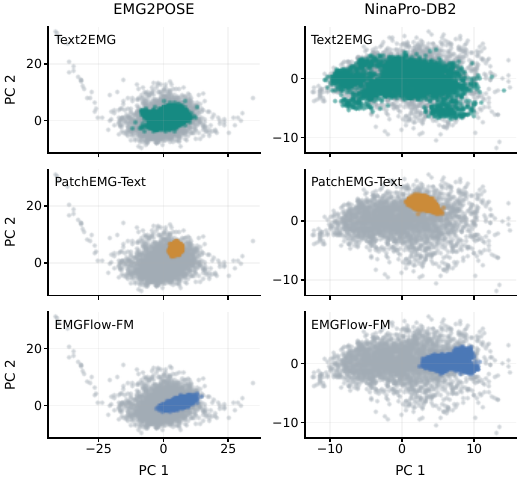}
\caption{Full-test PCA for EMG2POSE (left) and NinaPro-DB2 (right). Gray points are real records. Panels for each dataset share a projection and axis ranges. EMGFlow-FM is the text-conditioned flow-matching baseline.}
\label{fig:exp_distribution}
\end{figure}

Fig.~\ref{fig:exp_distribution} projects full-test physiological features into common coordinates. PCA~\cite{greenacre2022pca} is fitted to real test features, then fixed for all methods:
\begin{equation}
\begin{aligned}
z(X)&=(\phi(X)-\mu_{\mathrm{vis}})\oslash\sigma_{\mathrm{vis}},\\
y(X)&=W_2^\top[z(X)-\bar z_r],
\end{aligned}
\label{eq:vis_pca}
\end{equation}
where $W_2$ contains the leading two eigenvectors of the real-feature covariance. Text2EMG overlaps the main real-data regions, with fewer samples in some peripheral regions.

\subsection{Textual Control and Paraphrase Robustness}
\label{sec:exp_text}
\begin{table*}[!t]
\caption{Text conditioning and paraphrase robustness.}
\label{tab:exp_text}
\centering
\begingroup\small
\setlength{\tabcolsep}{2pt}\renewcommand{\arraystretch}{1.12}
\begin{tabular*}{\textwidth}{@{\extracolsep{\fill}}l*{8}{r}@{}}\hline
\textbf{A. Text conditioning} & \multicolumn{4}{c}{\textit{EMG2POSE}} & \multicolumn{4}{c}{\textit{NinaPro-DB2}}\\
\cline{2-5}\cline{6-9}
Condition & Canonical MAE$\downarrow$ & Switch MAE$\downarrow$ & $G_{\rm switch}\uparrow$ & FID$\downarrow$ & Canonical MAE$\downarrow$ & Switch MAE$\downarrow$ & $G_{\rm switch}\uparrow$ & FID$\downarrow$\\\hline
Label & 17.4059 & 17.3460 & 6.4862 & 54.7249 & 0.6512 & 0.6511 & 0.1644 & 48.3284\\
Sentence & 17.3401 & 17.1762 & 7.0072 & 56.1491 & 0.6628 & 0.6630 & 0.1816 & 38.2250\\
No Adapter & 17.6886 & 17.6387 & 5.6491 & 70.3991 & 0.6555 & 0.6557 & 0.1770 & 57.2501\\
No Activity Drive & 17.3890 & 17.2635 & 5.7989 & 68.4922 & 0.6845 & 0.6842 & 0.1753 & 50.0096\\
Activity Drive Only & 18.1991 & 18.0426 & 2.8870 & 625.1418 & 0.7991 & 0.7987 & 0.0567 & 579.8977\\
Text2EMG & \textbf{17.0581} & \textbf{16.8982} & \textbf{7.3770} & \textbf{49.3507} & \textbf{0.6322} & \textbf{0.6347} & \textbf{0.2113} & \textbf{30.1429}\\
\hline\end{tabular*}
\par\vspace{3pt}
\setlength{\tabcolsep}{3pt}
\begin{tabular*}{\textwidth}{@{\extracolsep{\fill}}ll*{6}{r}@{}}\hline
\multicolumn{2}{l}{\textbf{B. Paraphrase robustness}} & \multicolumn{3}{c}{\textit{EMG2POSE}} & \multicolumn{3}{c}{\textit{NinaPro-DB2}}\\
\cline{3-5}\cline{6-8}
Variant & Condition & MAE$\downarrow$ & Ind.$\downarrow$ & FID$\downarrow$ & MAE$\downarrow$ & Ind.$\downarrow$ & FID$\downarrow$\\\hline
Lexical & Sentence & 17.5918 & 17.6800 & 59.8011 & 0.6852 & 0.6895 & 46.5013\\
& No Adapter & 18.1682 & 18.0150 & 72.0625 & 0.7332 & 0.7653 & 67.2351\\
& No Activity Drive & 17.7278 & 17.5451 & 71.9018 & 0.7207 & 0.7509 & 50.5897\\
& Activity Drive Only & 18.2829 & 17.9147 & 625.2066 & 0.8300 & 0.8822 & 583.9425\\
& Text2EMG & \textbf{16.9868} & \textbf{16.9799} & \textbf{50.6876} & \textbf{0.6790} & \textbf{0.6830} & \textbf{36.3550}\\
\hline
Syntactic & Sentence & 17.6557 & 17.7518 & 58.0308 & 0.6786 & 0.6903 & 52.2315\\
& No Adapter & 18.0696 & 18.0119 & 70.7909 & 0.7532 & 0.7964 & 66.9990\\
& No Activity Drive & 17.8540 & 17.7078 & 70.3946 & 0.7529 & 0.7857 & 52.0312\\
& Activity Drive Only & 18.9639 & 18.6850 & 629.4000 & 0.8360 & 0.8859 & 583.0407\\
& Text2EMG & \textbf{17.5618} & \textbf{17.4979} & \textbf{53.7007} & \textbf{0.6680} & \textbf{0.6713} & \textbf{36.8532}\\
\hline\end{tabular*}
\endgroup
\par\smallskip
\begin{minipage}{\textwidth}
\footnotesize MAE and independent-decoder MAE (Ind.) use degrees for EMG2POSE and normalized glove units for NinaPro-DB2. FID denotes Physio-FID.
\end{minipage}
\end{table*}

Table~\ref{tab:exp_text} compares six conditions. Label uses learned action embeddings, Sentence pools valid tokens by masked mean, and No Adapter retains the full unadapted sequence. Text2EMG feeds the full adapted sequence and the activity drive to the second flow. No Activity Drive retrains the waveform flow with adapted tokens alone to measure the contribution of the drive. Activity Drive Only trains the first flow independently and uses its output to modulate a fixed band-limited carrier, providing a comparison for the learned waveform flow.

For each test record $i$, we select a test record $d(i)$ from a different action class as the new target. We hold the initial noise fixed and switch from $p_i$ to $p_{d(i)}$. We score both decoded motions against the measured kinematics $P_{d(i)}$ using the valid-frame mask $V_{d(i)}$. The switched-target motion MAE is
\begin{equation}
\operatorname{MAE}_{\mathrm{switch}}=
\big\langle e(\hat X_i^{p_{d(i)}};P_{d(i)},V_{d(i)})\big\rangle_{i\in\mathcal I_d}.
\label{eq:switch_mae}
\end{equation}
The action-switch gain relative to the new action target is
\begin{equation}
\begin{aligned}
G_{\mathrm{switch}}=\big\langle&
e(\hat X_i^{p_i};P_{d(i)},V_{d(i)})\\[-2pt]
&-e(\hat X_i^{p_{d(i)}};P_{d(i)},V_{d(i)})
\big\rangle_{i\in\mathcal I_d},
\end{aligned}
\label{eq:switch_gain}
\end{equation}
where $\mathcal I_d$ is determined by valid frames of the new targets.

Table~\ref{tab:exp_text}-B reports motion MAE, independent MAE, and Physio-FID for the Lexical 2 and Syntactic variants.

\begin{figure}[!t]
\centering
\includegraphics[width=0.90\columnwidth]{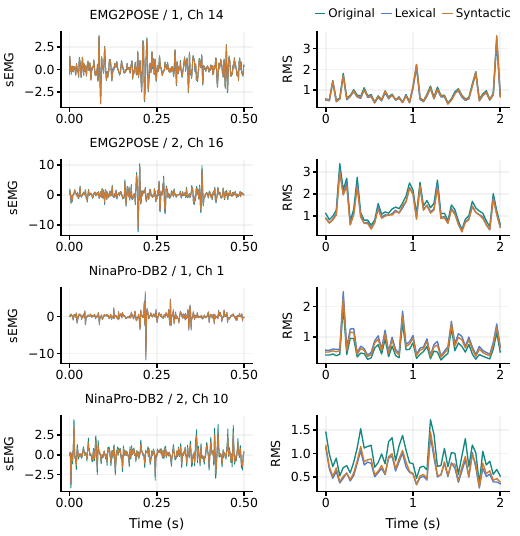}
\caption{Waveform and RMS responses to canonical (Original), lexical, and syntactic descriptions, with two actions per dataset. Noise is shared within each action. Trace colors identify the same description variants in both columns.}
\label{fig:exp_paraphrases}
\end{figure}

\begin{figure*}[!t]
\centering
\setlength{\tabcolsep}{1.5pt}
\renewcommand{\arraystretch}{1.0}
\begin{tabular}{@{}c@{\hspace{3pt}}cccc@{}}
& \footnotesize\textbf{Classic} & \footnotesize\textbf{Alternative} &
\footnotesize\textbf{Diverse} & \footnotesize\textbf{Precision}\\[-1pt]
\rotatebox{90}{\scriptsize\textbf{EMG2POSE}} &
\includegraphics[height=1.40in]{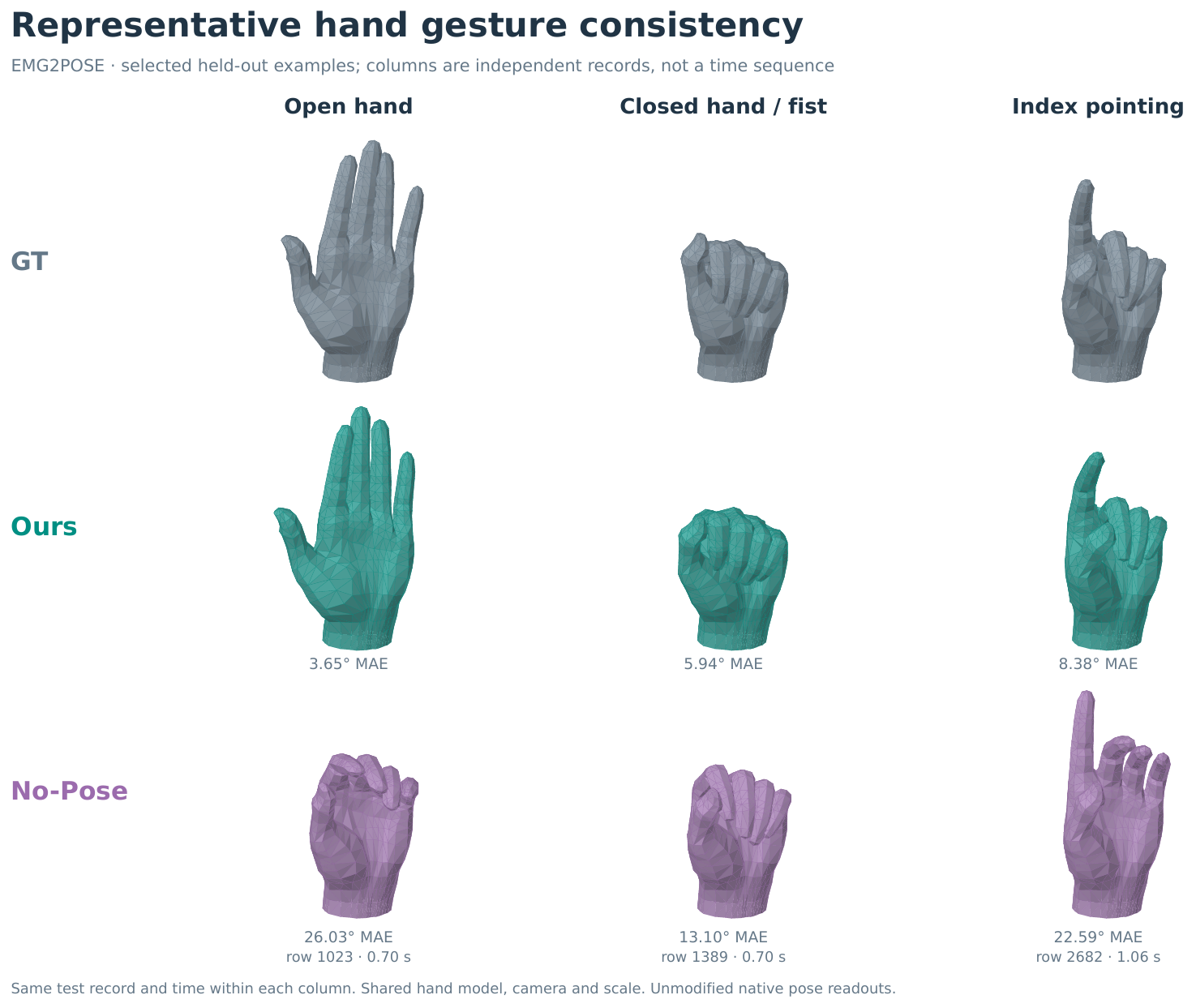} &
\includegraphics[height=1.40in]{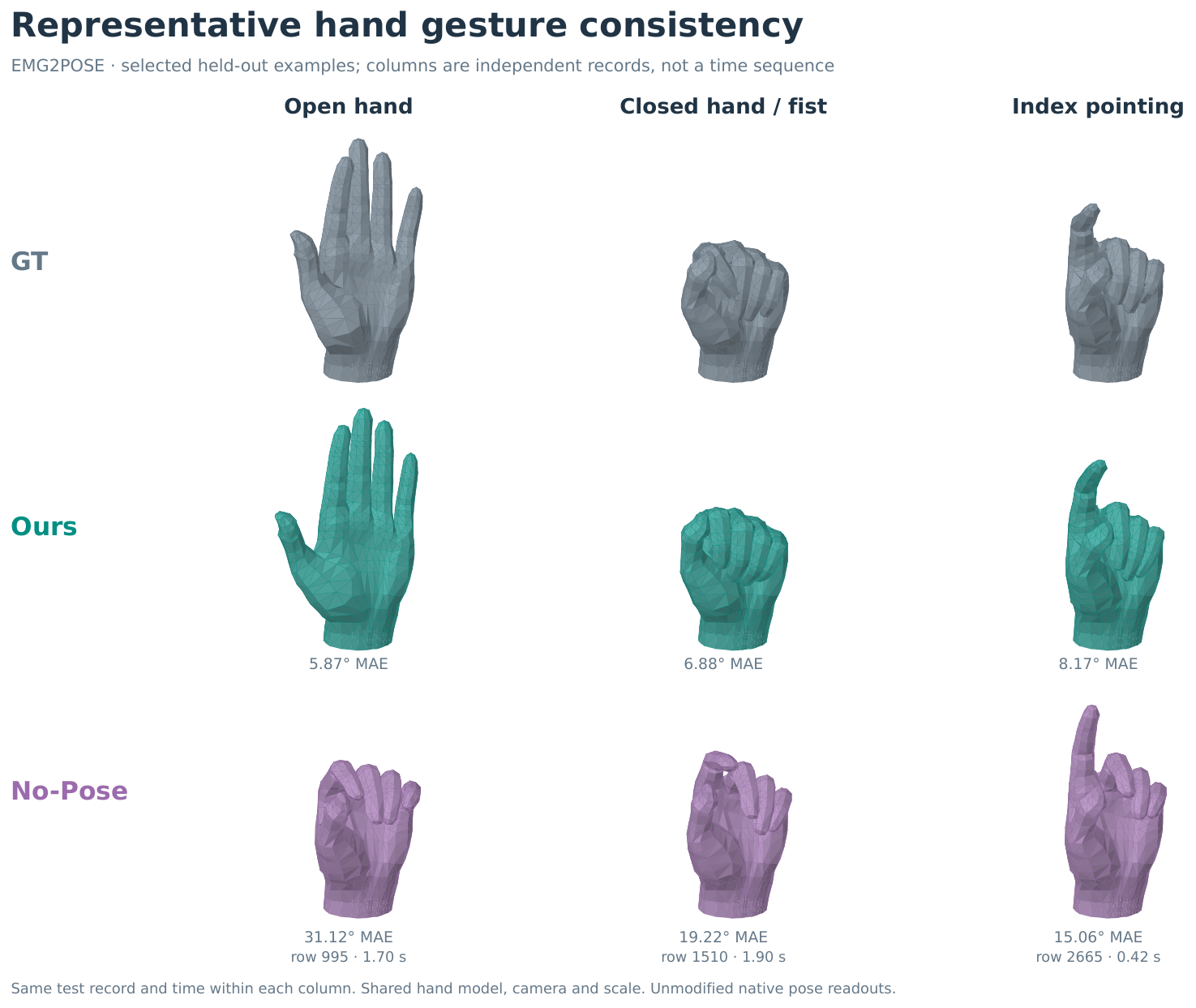} &
\includegraphics[height=1.40in]{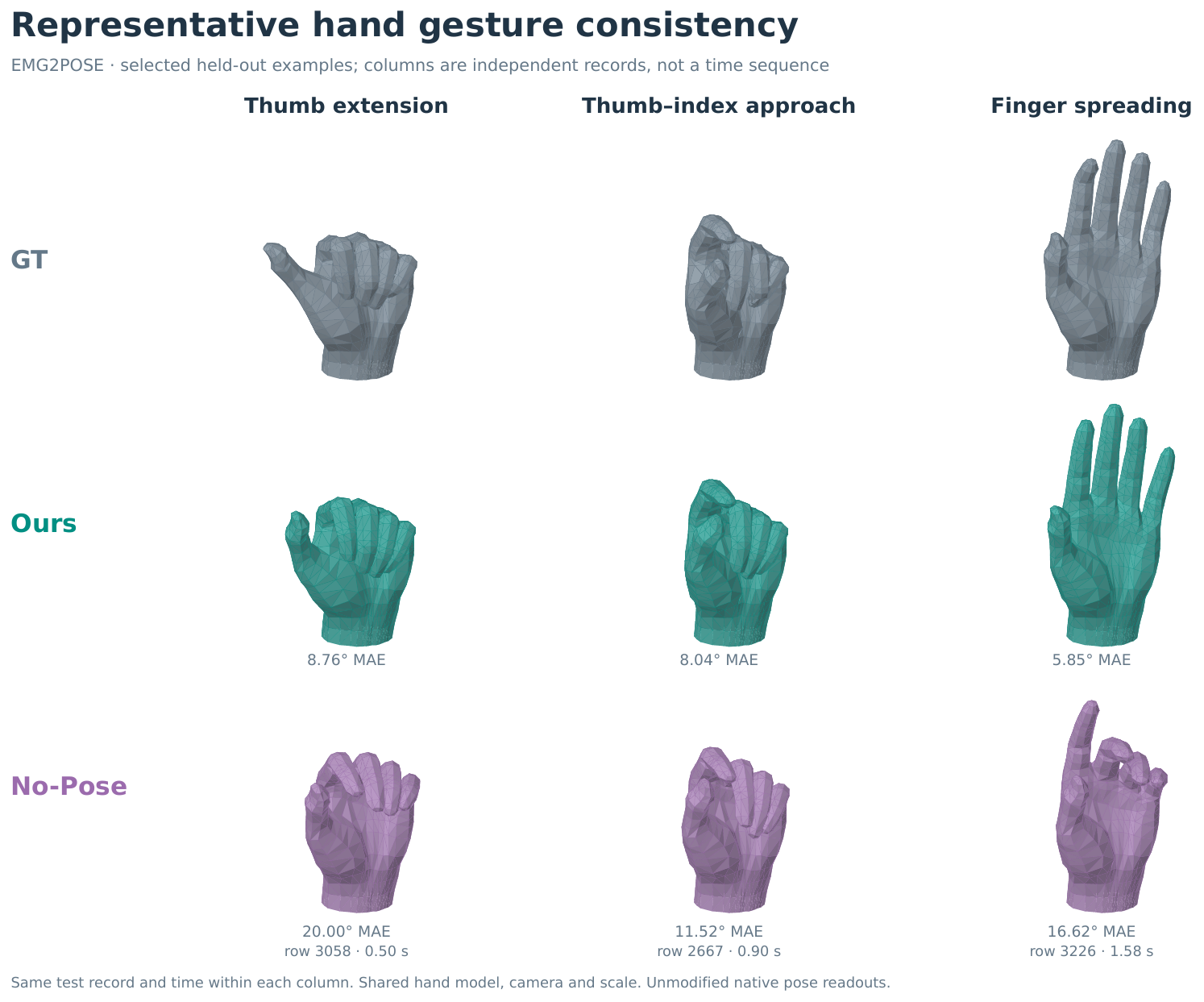} &
\includegraphics[height=1.40in]{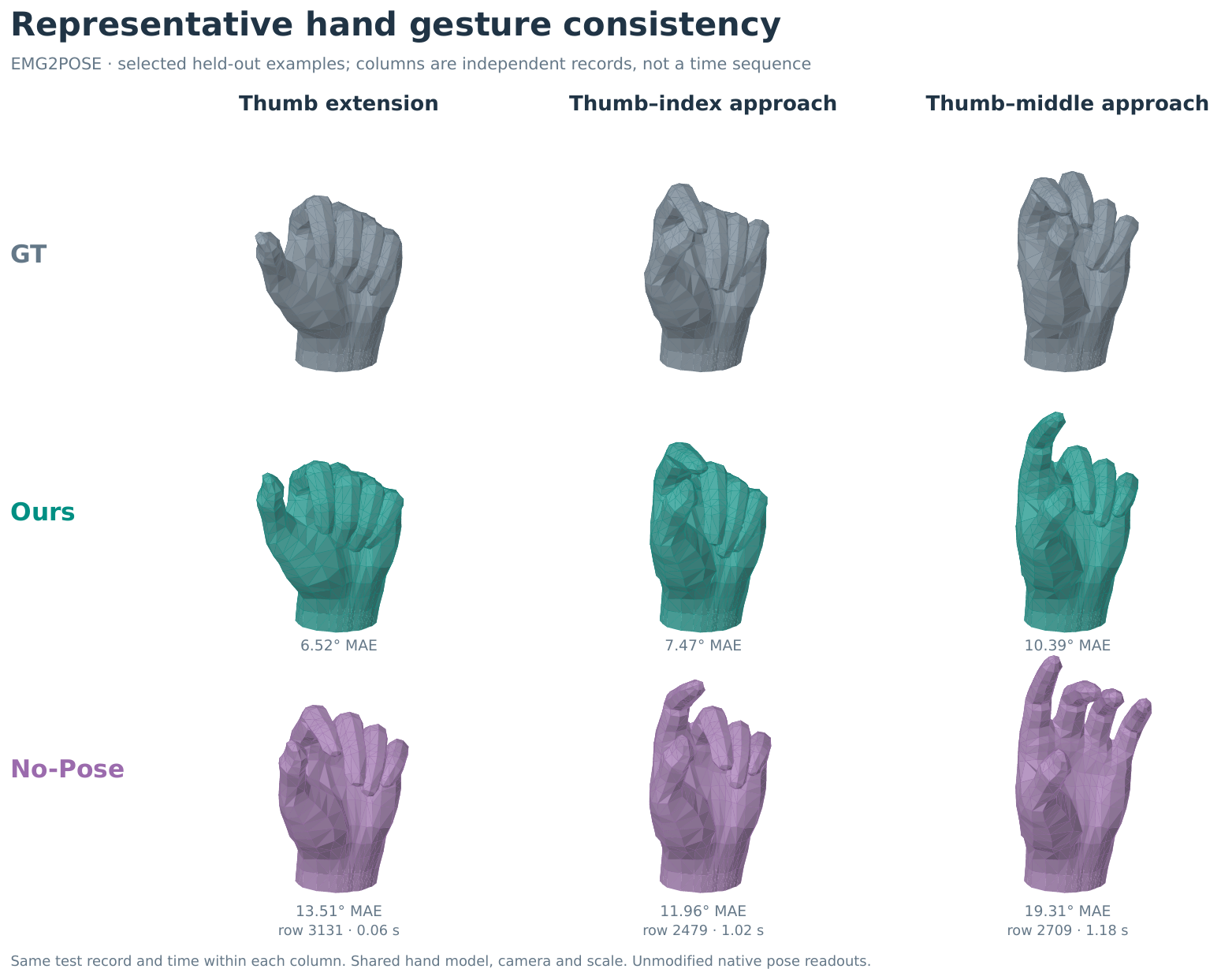}\\[2pt]
& \footnotesize\textbf{Classic} & \footnotesize\textbf{Grasp \& pinch} &
\footnotesize\textbf{Object grasps} & \footnotesize\textbf{Precision \& tool}\\[-1pt]
\rotatebox{90}{\scriptsize\textbf{NinaPro-DB2}} &
\includegraphics[height=1.40in]{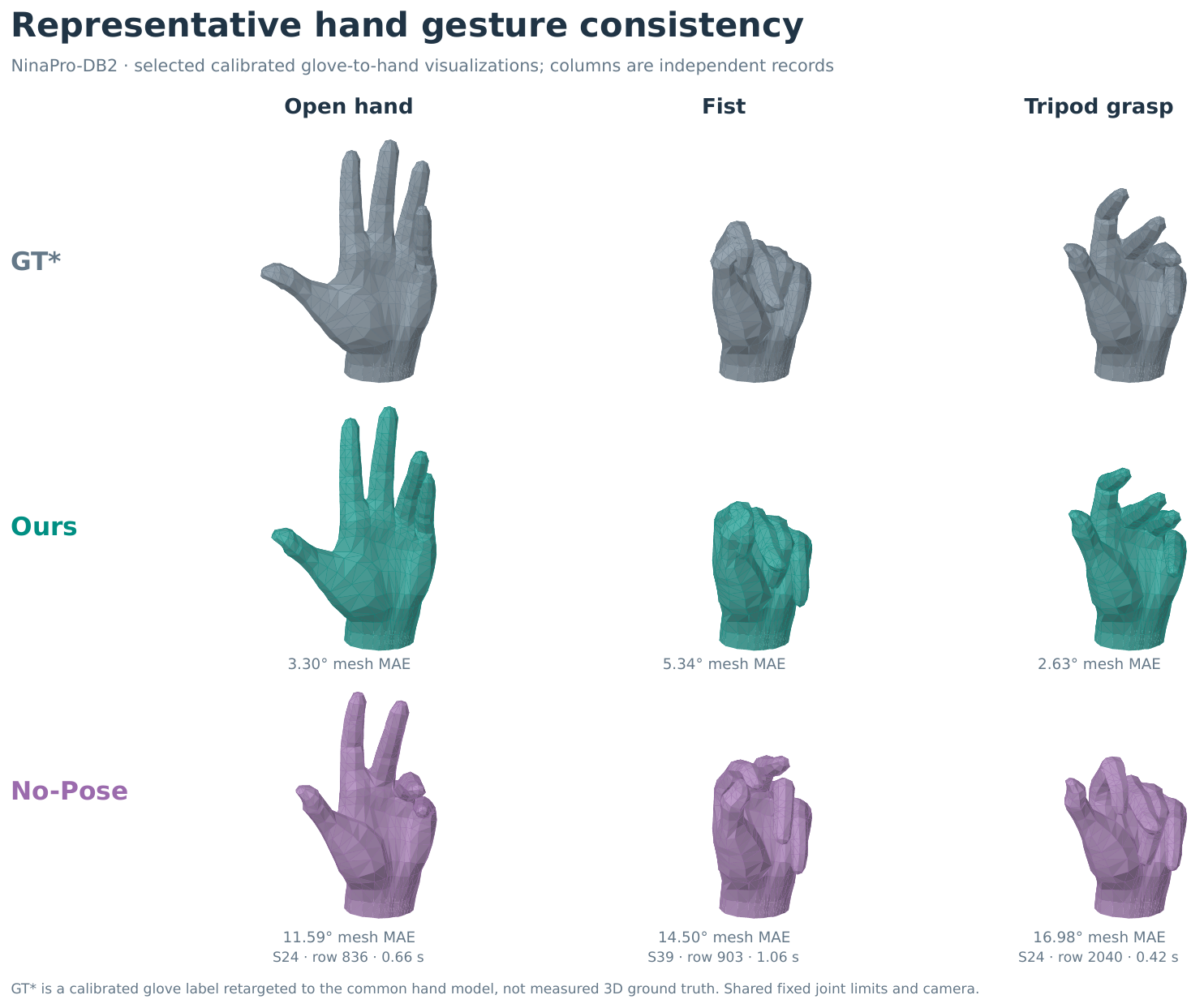} &
\includegraphics[height=1.40in]{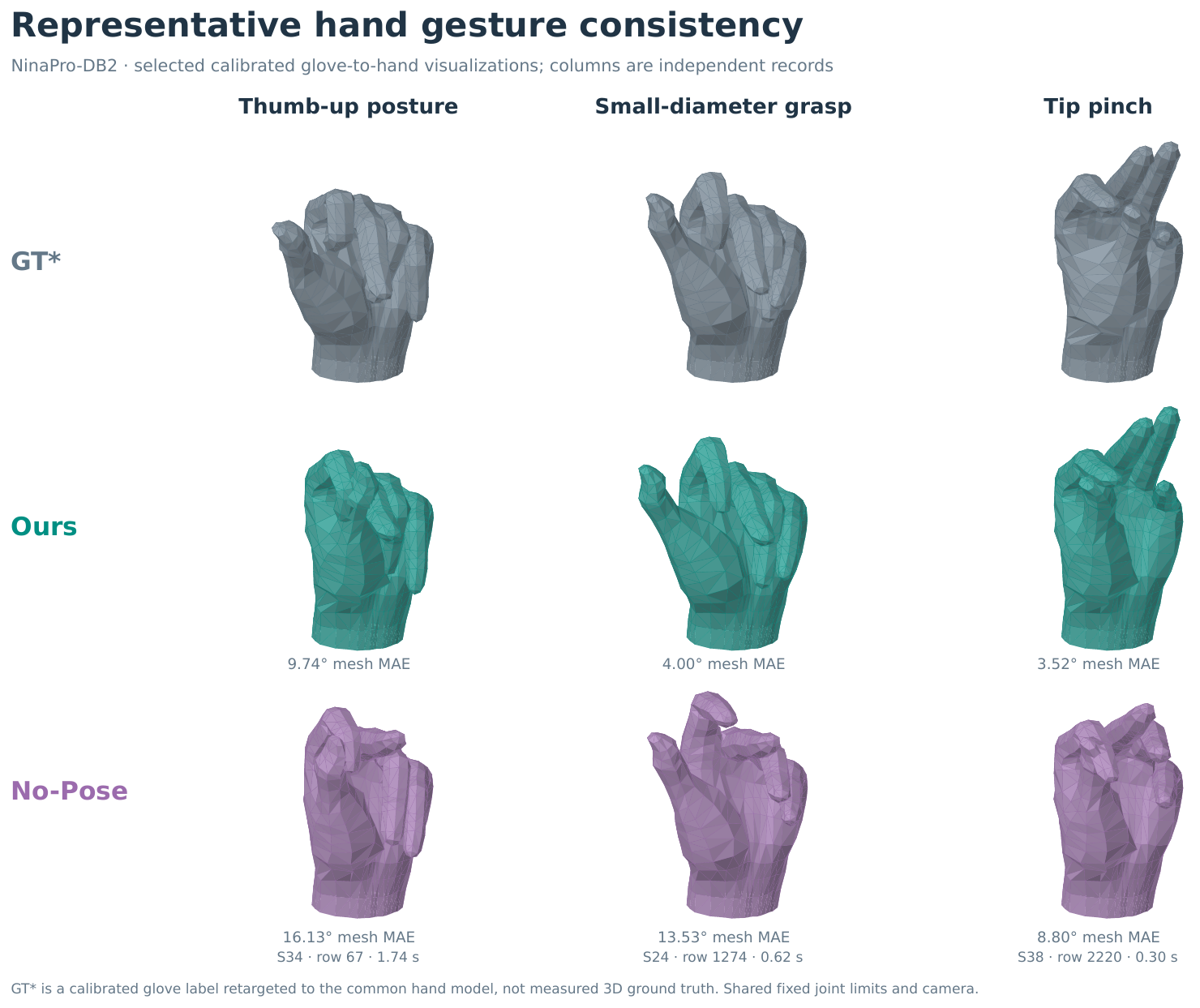} &
\includegraphics[height=1.40in]{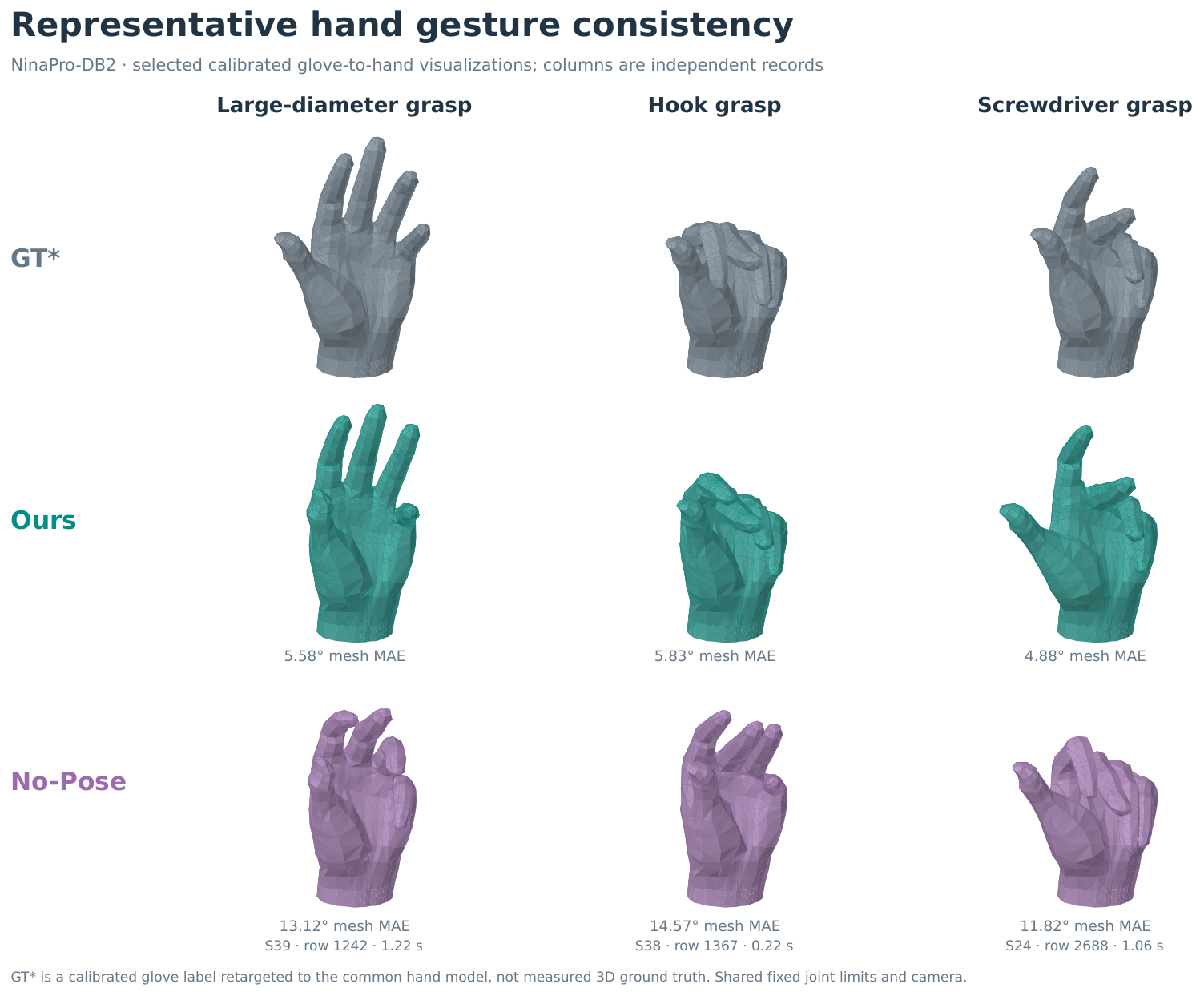} &
\includegraphics[height=1.40in]{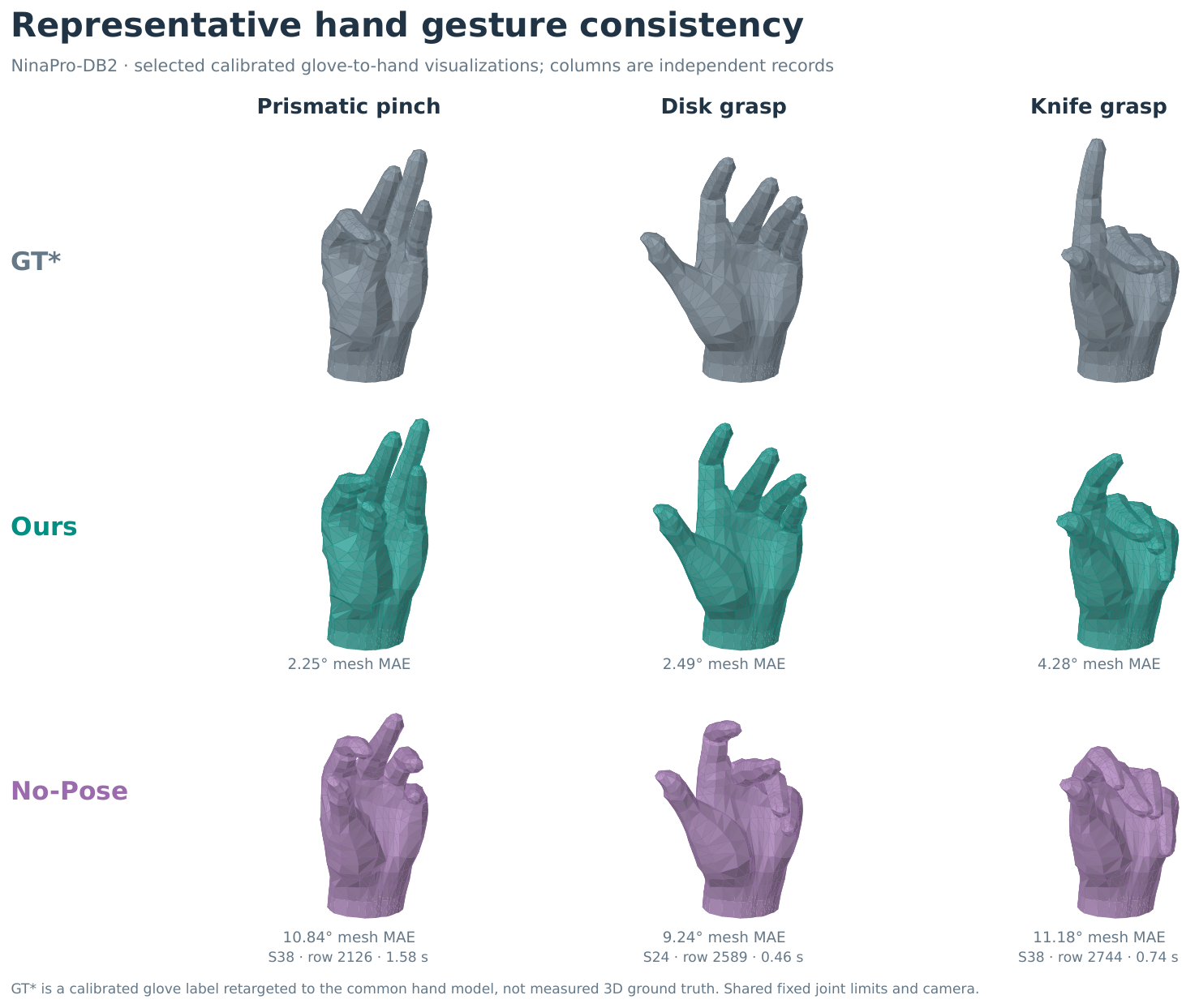}
\end{tabular}
\caption{Pose guidance. Each dataset shows four test records. Each column compares the reference pose, Text2EMG (Ours), and No-Pose at the same time in a test record. Annotations report angular MAE in degrees on the hand model. For NinaPro-DB2, GT* and the annotated errors use retargeted hand poses. Table~\ref{tab:exp_pose} reports NinaPro-DB2 errors in normalized glove units.}
\label{fig:exp_pose}
\end{figure*}

On both datasets, the full model gives the lowest motion MAE before and after switching descriptions, the highest action-switch gain, and the lowest Physio-FID under canonical descriptions (Table~\ref{tab:exp_text}-A). Removing the activity drive lowers action-switch gain and raises Physio-FID. Modulating a fixed carrier with the drive yields the highest Physio-FID. The full model also gives the lowest motion MAE, independent MAE, and Physio-FID under both types of paraphrase (Table~\ref{tab:exp_text}-B).

In Fig.~\ref{fig:exp_paraphrases}, all three descriptions of an action share the same noise. Across the three descriptions, the main bursts occur at similar times, with local differences in RMS amplitude.

\begin{table}[!t]
\caption{Pose-supervision ablations. Random uses a frozen random pose encoder, Mismatched uses mismatched pose targets, and Numeric uses a frozen pose observer.}
\label{tab:exp_pose}
\centering
\begingroup\small
\setlength{\tabcolsep}{3pt}\renewcommand{\arraystretch}{1.15}
\begin{tabular*}{\columnwidth}{@{\extracolsep{\fill}}lrrrr@{}}\hline
Supervision & FID$\downarrow$ & MAE$\downarrow$ & Ind.$\downarrow$ & $G_{\rm switch}\uparrow$\\\hline
\multicolumn{5}{l}{\textit{EMG2POSE}}\\
No-Pose & 51.1476 & 19.2122 & 19.0882 & 2.6335\\
Random & 61.5557 & 17.4761 & 17.4623 & 5.8059\\
Mismatched & 68.7406 & 22.5675 & 22.6793 & -4.0283\\
Numeric & 64.4479 & 17.0713 & 17.0345 & 6.3462\\
Text2EMG & \textbf{49.3507} & \textbf{17.0581} & \textbf{17.0079} & \textbf{7.3770}\\
\hline
\multicolumn{5}{l}{\textit{NinaPro-DB2}}\\
No-Pose & 34.7786 & 0.6562 & 0.6698 & 0.1122\\
Random & 47.0858 & 0.6447 & 0.6607 & 0.1661\\
Mismatched & 57.5337 & 0.7118 & 0.7269 & 0.0425\\
Numeric & 37.9024 & 0.6509 & 0.6500 & 0.2054\\
Text2EMG & \textbf{30.1429} & \textbf{0.6322} & \textbf{0.6212} & \textbf{0.2113}\\
\hline
\end{tabular*}
\endgroup
\end{table}

\subsection{Effect of Pose Guidance}
\label{sec:exp_pose}
Text2EMG leads all four metrics on both datasets (Table~\ref{tab:exp_pose}). Random freezes a randomly initialized pose encoder and fits the sEMG encoder and projection to embeddings of paired poses. Numeric uses masked MAE with a frozen pose observer. Both lower motion MAE and raise Physio-FID relative to No-Pose on both datasets. Mismatched targets raise motion MAE and yield negative action-switch gain on EMG2POSE.

Fig.~\ref{fig:exp_pose} compares poses at matched records and times, with the independent decoder recovering poses from generated EMG. Case selection considers action type, low full-model error, and the error gap with No-Pose. We render EMG2POSE hands from joint angles and use fixed retargeting of glove measurements for DB2 GT*.

\begin{table}[!t]
\caption{Target-channel generation across electrode layouts.}
\label{tab:exp_layout}
\centering
\begingroup\small
\setlength{\tabcolsep}{1.75pt}\renewcommand{\arraystretch}{1.08}
\begin{tabular*}{\columnwidth}{@{\extracolsep{\fill}}lrrrrrr@{}}\hline
Readout & FID$\downarrow$ & $E_{\rm env}\downarrow$ & $E_{\rm band}\downarrow$ & $E_{\rm corr}\downarrow$ & $E_{\rm adj}\downarrow$ & MAE$\downarrow$\\\hline
\multicolumn{7}{l}{\textit{EMG2POSE / Even to odd}}\\
Mean broadcast & 46.6357 & 0.9731 & 1.6239 & 0.6036 & 0.5080 & 21.3169\\
Waveform interp. & \textbf{24.6095} & 0.9696 & 1.5099 & 0.1801 & 0.3020 & 17.1372\\
Envelope interp. & 25.4136 & 0.9586 & 1.4927 & 0.1763 & 0.2969 & 17.0290\\
Conditional Ring & 25.1089 & \textbf{0.9550} & \textbf{1.4847} & \textbf{0.1719} & \textbf{0.2844} & \textbf{16.9756}\\
\hline
\multicolumn{7}{l}{\textit{EMG2POSE / Odd to even}}\\
Mean broadcast & 48.0107 & \textbf{0.9629} & 1.5541 & 0.6086 & 0.5169 & 21.0509\\
Waveform interp. & 32.0447 & 1.0007 & 1.5423 & 0.1950 & 0.3114 & 17.4742\\
Envelope interp. & 32.9430 & 0.9908 & 1.5251 & 0.1925 & 0.3002 & 17.2389\\
Conditional Ring & \textbf{31.7487} & 0.9799 & \textbf{1.5060} & \textbf{0.1830} & \textbf{0.2848} & \textbf{17.0967}\\
\hline
\multicolumn{7}{l}{\textit{EMG2POSE / Sparse sources}}\\
Mean broadcast & 43.7102 & 0.9411 & 1.5771 & 0.6072 & 0.3670 & 21.1089\\
Waveform interp. & 27.0517 & 0.9335 & 1.5063 & 0.2650 & 0.2801 & 17.0883\\
Envelope interp. & 27.1215 & 0.9194 & 1.4705 & 0.2621 & 0.2790 & 16.9746\\
Conditional Ring & \textbf{26.7334} & \textbf{0.9009} & \textbf{1.4319} & \textbf{0.2196} & \textbf{0.2457} & \textbf{16.9112}\\
\hline
\multicolumn{7}{l}{\textit{NinaPro-DB2 / Even to odd}}\\
Mean broadcast & 25.9168 & 1.0208 & 1.9612 & 0.6703 & 0.8790 & 0.8443\\
Waveform interp. & 16.7084 & 1.0252 & 1.9248 & 0.2493 & 0.3693 & 0.8240\\
Envelope interp. & 17.5698 & 1.0260 & 1.9208 & 0.2484 & 0.3550 & 0.8208\\
Conditional Ring & \textbf{16.2506} & \textbf{0.9611} & \textbf{1.7628} & \textbf{0.1764} & \textbf{0.2611} & \textbf{0.7881}\\
\hline
\multicolumn{7}{l}{\textit{NinaPro-DB2 / Odd to even}}\\
Mean broadcast & 24.8875 & 0.9878 & 1.8368 & 0.6561 & 0.8560 & 0.8135\\
Waveform interp. & 21.0318 & 1.1024 & 1.9323 & 0.2445 & 0.3736 & 0.7980\\
Envelope interp. & 17.9068 & 1.0058 & 1.7568 & 0.2381 & 0.3632 & 0.7802\\
Conditional Ring & \textbf{12.6802} & \textbf{0.8957} & \textbf{1.5822} & \textbf{0.1751} & \textbf{0.2211} & \textbf{0.7760}\\
\hline
\multicolumn{7}{l}{\textit{NinaPro-DB2 / Sparse sources}}\\
Mean broadcast & 38.7137 & 1.0551 & 1.9635 & 0.7101 & 0.7617 & 0.7904\\
Waveform interp. & 29.9796 & 1.0231 & 1.8566 & 0.6265 & 0.6637 & 0.7757\\
Envelope interp. & 29.3243 & 0.9856 & 1.8442 & 0.6214 & 0.6572 & 0.7768\\
Conditional Ring & \textbf{29.0883} & \textbf{0.9025} & \textbf{1.7375} & \textbf{0.3679} & \textbf{0.5167} & \textbf{0.7609}\\
\hline
\end{tabular*}
\par\smallskip
\parbox{\columnwidth}{\footnotesize MAE is in degrees for EMG2POSE and normalized glove units for NinaPro-DB2.}
\endgroup
\end{table}

\subsection{Electrode Configuration Adaptation}
\label{sec:exp_layout}
Within each dataset's original electrode ring, we evaluate even-to-odd, odd-to-even, and sparse-source layouts with source/target counts of 8/8, 8/8, and 4/12 on EMG2POSE and 4/4, 4/4, and 2/6 on DB2. Training and validation use source channels. We score synthesized signals against the held-out target channels and normalize features by type using training source channels. For motion evaluation, we periodically interpolate target waveforms back to source positions before frozen decoding.

All four readouts use the same generated source waveforms \(\hat X_r\). Equation~\eqref{eq:baseline-readouts} defines the three baselines.
\begin{equation}
\label{eq:baseline-readouts}
\begin{aligned}
\hat x_{\mathrm{mean}}(q)&=\frac1R\sum_j\hat x_{r,j},\\
\hat x_{\mathrm{wave}}(q)&=\sum_j W_{qj}\hat x_{r,j},\\
\hat x_{\mathrm{env}}(q)&=\mathcal M_{(Wa)_q}
\big(\hat x_{\mathrm{wave}}(q)\big).
\end{aligned}
\end{equation}
Here, \(a=\log\operatorname{RMS}_K(\hat X_r)\), and \(W\) contains periodic linear-interpolation weights. The adjacent-channel correlation error is
\begin{equation}
E_{\mathrm{adj}}=\frac1{NQ}\sum_{i=1}^N\sum_{q=1}^Q
|R_i(q,\pi(q))-\hat R_i(q,\pi(q))|,
\label{eq:adj_corr}
\end{equation}
where $\pi(q)$ is the next target electrode, including wraparound.

\begin{figure*}[!t]
\centering
\includegraphics[width=\textwidth]{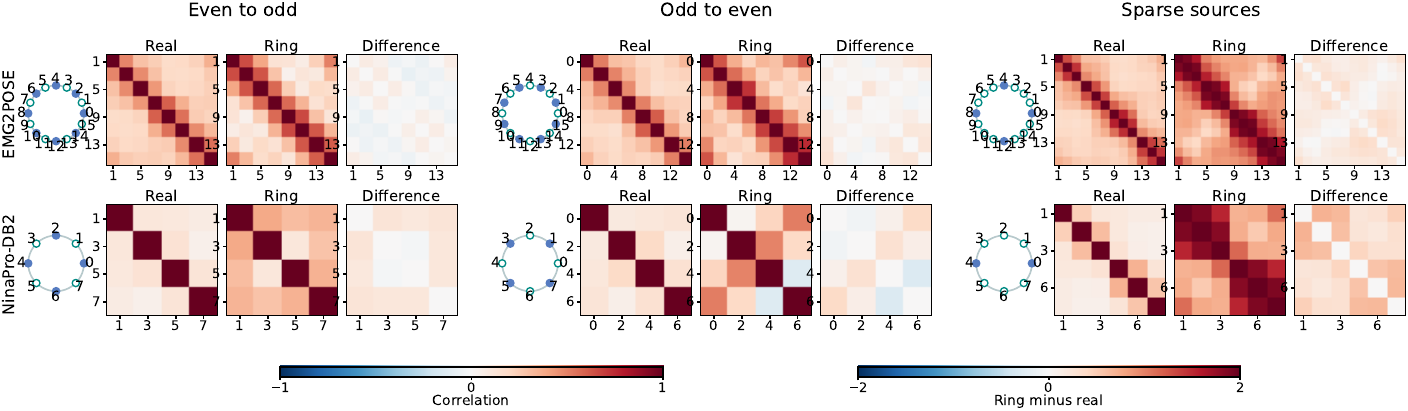}
\caption{Electrode layouts and target-channel correlations for EMG2POSE (top) and NinaPro-DB2 (bottom). Filled/open markers denote source/target electrodes. Each layout shows real, Ring-generated, and difference matrices, averaged over 256 test records.}
\label{fig:exp_layout}
\end{figure*}

Fig.~\ref{fig:exp_layout} shows channel-correlation patterns across the six layouts.

\begin{equation}
\begin{aligned}
\bar R&=\frac1M\sum_{i\in\mathcal J}R_i,&
\bar{\hat R}&=\frac1M\sum_{i\in\mathcal J}\hat R_i,\\
\Delta R&=\bar{\hat R}-\bar R,& M&=256.
\end{aligned}
\label{eq:mean_corr}
\end{equation}
The tabulated correlation errors are averaged over records.

Conditional Ring gives the lowest adjacent-channel correlation error in every tested layout and leads on all metrics on NinaPro-DB2 (Table~\ref{tab:exp_layout}). On EMG2POSE, it leads except for Physio-FID in the even-to-odd layout and envelope error in the odd-to-even layout, where waveform interpolation and mean broadcast perform best, respectively.

In sparse-source DB2, generated signals have higher off-diagonal correlations than real signals.

\subsection{Discussion}
\label{sec:discussion}

The text ablations show how action descriptions guide synthesis (Table~\ref{tab:exp_text}). Semantic adaptation lowers motion MAE and Physio-FID under both lexical and syntactic paraphrases. Removing the activity drive reduces action-switch gain. When the drive modulates a fixed carrier, shifts in mean and median frequency account for most of the Physio-FID under canonical descriptions. Together, these findings explain the division of work between the flows. The drive guides the timing of muscle activity, and the waveform flow learns its spectral detail.

Pose and EMG representations share information about movement~\cite{cui2025cpep,cui2026embridge}. Compared with Numeric, learned pose representations yield lower Physio-FID on both datasets, with similar motion MAE on EMG2POSE and lower MAE on NinaPro-DB2. Using mismatched pose targets during training reduces action-switch gain (Table~\ref{tab:exp_pose}). Across electrode layouts, Ring adaptation couples the carriers according to electrode geometry and yields the lowest adjacent-channel correlation error in all six layouts (Table~\ref{tab:exp_layout}).

\FloatBarrier
\Needspace{3\baselineskip}
\section{Conclusion}
\label{sec:conclusion}

Text2EMG generates multichannel sEMG from hand-action descriptions through hierarchical flow matching. A frozen MacBERT encoder and a residual semantic adapter produce the adapted token sequence. The first flow predicts a 25 Hz activity drive from this sequence, and the second reads the same tokens through cross-attention and synthesizes sample-level waveforms under the drive. Hand pose measurements provide motor-consistency supervision during training, and configuration-aware Ring adaptation synthesizes signals at unobserved target electrodes.

On EMG2POSE and NinaPro-DB2, Text2EMG achieves the lowest Physio-FID and motion MAE in the overall comparison. Semantic adaptation and the activity drive improve action-switch gain and paraphrase robustness, learned pose representations lower Physio-FID, and Ring adaptation yields the lowest adjacent-channel correlation error across all six strict layouts. Future work will extend Ring adaptation to non-periodic and high-density electrode arrays, broaden the descriptions to open-vocabulary and multilingual inputs, and evaluate real-time generation in closed-loop myoelectric control.

\section*{Acknowledgment}

The authors used ChatGPT (OpenAI) to assist in implementing the methods, improving the readability of the paper, and producing preliminary figure sketches. The implementation code was tested, and all language edits were checked to ensure that the technical content was preserved. The authors take full responsibility for the final content of this article, including all AI-assisted text, code, and figures.

\FloatBarrier
\providecommand{\BIBdecl}{}
\renewcommand{\BIBdecl}{\setlength{\baselineskip}{8.6pt}}
\bibliographystyle{IEEEtran}
\bibliography{references}

\end{document}